\documentclass[journal]{IEEEtran}
\usepackage{amsmath,amssymb,bm}
\usepackage{cite}
\usepackage{graphicx}
\usepackage{stfloats,placeins}
\usepackage{xcolor}
\usepackage{algorithm}
\usepackage{algpseudocode}
\usepackage[hidelinks]{hyperref}

\begin{document}
\title{Secant-Guided Counterfactual Evolution of Dynamical Systems via Physics-Informed Inverse Learning}
\author{Jianxin Xie%
\thanks{Jianxin Xie is with the School of Data Science, University of Virginia, Charlottesville, VA, USA (e-mail: hcf7fd@virginia.edu).}}

\maketitle
\setlength{\abovedisplayskip}{6pt plus 1pt minus 2pt}
\setlength{\belowdisplayskip}{6pt plus 1pt minus 2pt}
\setlength{\abovedisplayshortskip}{3pt plus 1pt minus 1pt}
\setlength{\belowdisplayshortskip}{4pt plus 1pt minus 1pt}

\begin{abstract}
Physics-informed inverse learning reconstructs unobserved system dynamics and estimates physical parameters from limited, indirect observations. However, accurate reconstruction of factual dynamics does not necessarily ensure reliable prediction under unseen interventions, particularly when the identified physical models are imperfect. Existing counterfactual learning methods generally rely on multiple trajectories collected under diverse intervention conditions, which are often expensive or infeasible to acquire in complex physical systems. Conventional model correction methods improve factual model fidelity without explicitly characterizing responses to unseen interventions. Consequently, counterfactual prediction from indirect observations of a single factual trajectory remains a fundamental challenge. To address this challenge, we propose Secant-Guided Counterfactual Evolution (SGCE), a physics-informed learning framework that extracts dynamical response information from reconstructed factual dynamics. SGCE shifts the learning objective from individual state transitions to the evolution of state differences, identifying a shared, low-dimensional correction through nonlinear secants and physical parameter sensitivities. The identified correction is subsequently incorporated into a factual-anchored propagation mechanism that reevaluates its dynamical contribution at evolving counterfactual states under prescribed interventions.
Numerical experiments on cardiac electrophysiological dynamics demonstrate the superior performance of SGCE under both individual and sequential unseen interventions across different observation noise levels, highlighting the effectiveness of response-oriented learning for counterfactual prediction under imperfect physics.
\end{abstract}

\section{Introduction}
\label{sec:introduction}

Learning the underlying dynamics of complex physical systems from limited and indirect observations is a fundamental problem across science and engineering~\cite{ljung2010perspectives,brunton2016sindy}. Beyond reconstructing the dynamics of the system of interest, a particularly important objective is to predict how a system would evolve under interventions that have not been previously observed~\cite{kubo1966fdt,gritsun2007response,giorgini2025fdt,zagli2026koopman}. Such counterfactual prediction capabilities are essential for scientific discovery, intervention planning, personalized treatment, and the operation of digital twins~\cite{friston2022mitigations,bica2020crn,kapteyn2021digitaltwin}. However, acquiring observations under diverse intervention conditions is often expensive, or even infeasible, particularly in systems involving complex physical processes or safety-critical applications~\cite{kreutz2009design,willems2005excitation,vanwaarde2020informativity}. This motivates the development of learning frameworks that can predict counterfactual dynamics from factual observations under potentially imperfect knowledge of the governing physics.

Existing approaches to counterfactual prediction can be broadly categorized into data-driven and mechanistic modeling approaches, as well as hybrid approaches that integrate both. Data-driven approaches learn intervention-dependent dynamics from longitudinal observations, employing recurrent neural networks, transformers, and neural differential equations to characterize the relationships between historical observations, interventions, and subsequent outcomes~\cite{bica2020crn,seedat2022ncde,melnychuk2022transformer,jiang2023cfgode,chen2018neuralode}. However, the effectiveness of these approaches depends on the informativeness of the available data regarding the interventions of interest. When observations under diverse intervention conditions are limited or unavailable, purely data-driven models may struggle to distinguish the effects of interventions from other factors governing system evolution. Mechanistic models provide an alternative by explicitly describing the relationships between system states, external inputs, and their temporal evolution~\cite{rubenstein2018dynamic}. Recent studies have demonstrated that incorporating mechanistic knowledge into counterfactual modeling can improve prediction with limited intervention data~\cite{ness2019integrating,mu2025odediff,yao2026reroute}. 
These studies primarily focus on predicting observable outcomes or improving existing dynamical models. A distinct challenge arises in physical inverse problems, where the underlying system dynamics are not directly observable and the governing physics may be only partially known.

Physics-informed learning provides a powerful framework for reconstructing underlying system dynamics~\cite{xie2023inverse,xie2022active,zhu2025local} and identifying unknown physical parameters from limited and indirect observations~\cite{karniadakis2021piml}. In particular, physics-informed neural networks (PINNs) incorporate governing equations into the learning objective, enabling the simultaneous reconstruction of unobserved system states and estimation of physical parameters~\cite{raissi2019pinn,haywoodalexander2025response,herreromartin2022eppinns}. The identified physical models can subsequently be used to predict system evolution under modified external inputs or alternative operating conditions, as demonstrated in recent PINN-based system identification and control frameworks~\cite{alla2025pinn,razmi2026unified}. However, the reconstructed dynamics and identified physical parameters are subject to uncertainties arising from limited observability~\cite{xie2026fossa}, measurement noise, inverse problem ill-posedness~\cite{raue2009profile,villaverde2016identifiability}, and potential inadequacies of the governing physical models~\cite{yang2021bpinns,mishra2022inverse,zou2024misspecification}. Since inverse learning primarily constrains the physical model through its agreement with factual observations and the assumed governing equations, its ability to characterize system responses to unseen interventions remains uncertain. Consequently, accurate reconstruction of factual dynamics does not necessarily translate into reliable counterfactual prediction~\cite{aalaila2026counterfactual}.

To improve the reliability of counterfactual prediction under imperfect physics, an intuitive strategy is to correct the physical model using available factual data. Conventional parameter calibration methods adjust physical parameters to reduce discrepancies between model predictions and observations~\cite{kennedy2001calibration,brynjarsdottir2014discrepancy,ramsay2007smoothing}. Beyond parameter calibration, hybrid physics--data modeling approaches learn additional correction functions to account for deficiencies in the governing equations or systematic errors in state predictions~\cite{rackauckas2020ude,yin2021aphynity,ebers2024discrepancy,zou2024misspecification}. Recent studies have further extended hybrid modeling to counterfactual prediction by incorporating mechanistic intervention pathways into pretrained scientific emulators or augmenting physical solvers with learned residual corrections~\cite{yao2026reroute,yu2026physcast}. However, existing counterfactual-oriented hybrid modeling approaches often rely on pretrained dynamical models or additional training trajectories with state-level supervision. This limits their applicability to inverse problems where the available data consist solely of indirect observations of a single factual trajectory. Recent studies have highlighted the limitations of counterfactual prediction arising from uncertainties in reconstructed states and estimated physical parameters~\cite{aalaila2026counterfactual}. However, the identification of model corrections that improve the prediction of intervention-induced state deviations using only a single reconstructed factual trajectory remains insufficiently explored.

 In this work, we propose Secant-Guided Counterfactual Evolution (SGCE), a physics-informed learning framework that extracts dynamical response information from reconstructed factual trajectories and transfers it to counterfactual prediction. Instead of directly estimating a high-dimensional state-space correction operator, SGCE exploits the parameter sensitivities of the physical evolution operator~\cite{cacuci1981sensitivity} to identify a shared, low-dimensional correction by matching the evolution of state differences extracted from the factual trajectory with their corresponding nonlinear physics predictions. During counterfactual prediction, the identified correction is reevaluated at evolving counterfactual states under prescribed interventions while propagating intervention-induced deviations relative to the frozen factual trajectory. This formulation retains the nonlinear characteristics of the governing physics, ensures exact consistency with the reconstructed factual dynamics in the absence of intervention, and requires neither additional counterfactual observations nor retraining of the inverse neural network within the reconstructed factual horizon. Numerical experiments on cardiac electrophysiological dynamics~\cite{aliev1996model} demonstrate substantial improvements in counterfactual prediction under both individual and sequential unseen interventions across different observation noise levels.

The main contributions of this work are summarized as follows:
\begin{enumerate}
    \item \textbf{Response-oriented learning from factual dynamics.} We establish a connection between the evolution of state differences embedded in factual dynamics and the dynamical response to unseen interventions. This formulation shifts the learning focus from reconstructing individual system states to characterizing how differences between system states evolve, providing a new perspective on counterfactual prediction from physics-informed inverse learning.

    \item \textbf{Physics-structured secant-guided response identification.} We develop a nonlinear secant-based learning formulation that exploits physical parameter sensitivities to identify a shared correction from reconstructed factual dynamics. The formulation reduces the dimensionality of response correction and provides a physics-structured alternative to unrestricted Jacobian completion~\cite{broyden1965secant,fang2009multisecant}, whose correction is confined to the state directions represented by factual secants.

    \item \textbf{Nonlinear counterfactual deviation propagation.} We develop a factual-anchored counterfactual evolution mechanism that transfers the identified correction through state- and intervention-dependent physical response sensitivities. The resulting formulation preserves the nonlinear physical response and enables the prediction of unseen intervention outcomes without additional observations or neural network retraining.
\end{enumerate}

\section{Related Work}
\label{sec:related_work}

Counterfactual prediction of dynamical systems has been investigated across various disciplines to characterize system evolution under alternative intervention conditions. One major research direction involves data-driven counterfactual learning from longitudinal observations, with particular emphasis on mitigating confounding bias associated with time-varying interventions. Lim et al.~\cite{lim2018rmsn} introduced recurrent marginal structural networks that incorporate propensity weighting into sequential outcome prediction. Bica et al.~\cite{bica2020crn} developed adversarially balanced representations to reduce the dependence between historical system states and treatment assignments. To better capture long-range temporal dependencies and accommodate irregular observations, Melnychuk et al.~\cite{melnychuk2022transformer} introduced a causal transformer architecture, whereas Seedat et al.~\cite{seedat2022ncde} formulated counterfactual prediction using neural controlled differential equations. However, these approaches generally rely on observational datasets containing variation in historical intervention conditions. When such variation is insufficient or unavailable, mechanistic knowledge provides an alternative source of information for counterfactual prediction. Along this direction, Mu et al.~\cite{mu2025odediff} developed ODE-Diff, which extracts structured guidance from imperfect mechanistic models to facilitate probabilistic counterfactual trajectory generation. Yao et al.~\cite{yao2026reroute} proposed ReRoute, which incorporates known intervention pathways into pretrained scientific emulators and adapts them using factual data without requiring controlled intervention experiments for adaptation. Nevertheless, the reliability of mechanistic knowledge remains a fundamental concern. Aalaila et al.~\cite{aalaila2026counterfactual} demonstrated that accurate factual state estimation can coexist with substantially inaccurate counterfactual trajectories in the presence of parameter uncertainty and complex nonlinear dynamics. These findings motivate the investigation of how information embedded in factual dynamics can be exploited to improve the predictive capability of imperfect physical models specifically for unseen interventions.

Physics-informed machine learning has received considerable attention for its ability to integrate observational data with governing physical laws, as well as in inverse problems where the underlying system states and physical parameters are not directly observable~\cite{karniadakis2021piml}. The seminal work of Raissi et al.~\cite{raissi2019pinn} established a unified physics-informed neural network framework for solving forward and inverse problems governed by nonlinear partial differential equations. Building upon this framework, subsequent studies have extended physics-informed learning to increasingly challenging inverse problems. Raissi et al.~\cite{raissi2020hidden}, for example, developed a hidden fluid mechanics framework that reconstructs unobserved velocity and pressure fields from flow visualization data, while Herrero Martin et al.~\cite{herreromartin2022eppinns} developed EP-PINNs to jointly reconstruct cardiac electrical dynamics and identify electrophysiological tissue properties. To address uncertainties arising from incomplete and noisy observations, Yang et al.~\cite{yang2021bpinns} incorporated Bayesian inference into PINNs, enabling uncertainty quantification in both state prediction and parameter identification. Beyond identifying unknown parameters within predefined physical equations, Chen et al.~\cite{chen2021scarce} integrated PINNs with sparse regression to discover governing equations from scarce observations. Although these advances have substantially enhanced the capability of physics-informed learning to reconstruct hidden dynamics and identify underlying physical mechanisms, their primary objectives concern explaining observed system behaviors. Accurate factual reconstruction, however, does not necessarily ensure that the identified physical model adequately characterizes the dynamical responses to previously unseen interventions.

Improving the predictive capability of imperfect physical models has traditionally been addressed through parameter calibration and model discrepancy correction. Kennedy and O'Hagan~\cite{kennedy2001calibration} established a Bayesian calibration framework that accounts for both parameter uncertainty and systematic discrepancies between physical simulations and observations. Subsequently, Brynjarsd{\'o}ttir and O'Hagan~\cite{brynjarsdottir2014discrepancy} demonstrated that neglecting model discrepancy can lead to biased parameter estimates and unreliable predictions, highlighting the limitations of parameter calibration alone. With advances in machine learning, hybrid modeling approaches have increasingly incorporated learnable components to compensate for incomplete physical knowledge. Pathak et al.~\cite{pathak2018hybrid} combined imperfect mechanistic models with reservoir computing to improve the forecasting of chaotic dynamical systems. Pan and Duraisamy~\cite{pan2018closure} employed data-driven operator inference to identify unresolved closure dynamics.
Recognizing the importance of preserving known physical mechanisms during model correction, Yin et al.~\cite{yin2021aphynity} developed APHYNITY, which encourages the physical model to explain as much of the observed dynamics as possible while minimizing the contribution of the learned augmentation. More recently, Ebers et al.~\cite{ebers2024discrepancy} distinguished systematic state-space residuals from deterministic errors in governing dynamics and developed corresponding discrepancy modeling strategies. While these approaches improve physical model fidelity through parameter adjustment or learned dynamical augmentation, their objectives primarily target discrepancies in individual state trajectories or governing dynamics. In contrast, counterfactual prediction additionally requires accurate characterization of how intervention-induced differences between system states evolve. This distinction motivates identifying physical model corrections through state-transition differences instead of exclusively through individual state-prediction errors.

Characterizing the evolution of differences between system states is closely associated with dynamical sensitivity analysis and Jacobian estimation. The mathematical foundations of extracting directional sensitivity information from finite state differences can be traced to classical secant methods. Dennis and Schnabel~\cite{dennis1979secant} established a least-change secant formulation that updates an existing Jacobian approximation while incorporating newly available directional information. Related principles have subsequently been exploited in data-driven dynamical system identification. Deyle et al.~\cite{deyle2016smap} employed locally weighted regression to estimate state-dependent Jacobians from nonlinear time-series observations.
Beyond directly estimating dynamical operators, sensitivity information has also been incorporated into neural network training to improve the fidelity of learned functions. Czarnecki et al.~\cite{czarnecki2017sobolev} introduced Sobolev training, which incorporates target derivatives alongside function values into the learning objective. More recently, Park et al.~\cite{park2024statistical} demonstrated that incorporating Jacobian information into dynamical system learning improves the reproduction of long-term statistical properties, even when conventional trajectory-prediction errors are already small. 
However, obtaining reliable sensitivity information from limited trajectory observations remains challenging. Xin et al.~\cite{xin2025linearized} investigated the identification of linearized nonlinear dynamics using multiple experimentally initialized trajectories and demonstrated the potential insufficiency of identification from a single trajectory. These findings highlight two challenges relevant to counterfactual prediction from reconstructed factual dynamics: the true state Jacobian is generally unavailable, and the available factual trajectory may inadequately represent the state directions induced by unseen interventions. Instead of directly learning an unrestricted Jacobian or requiring explicit derivative supervision, the present work exploits physical parameter sensitivities to identify a shared correction from nonlinear factual secants. The identified correction is subsequently evaluated at evolving counterfactual states to characterize finite intervention-induced deviations while retaining the nonlinear physical response.

\setcounter{section}{2}
\section{Methodology}
\label{sec:method}

We develop a framework for predicting the counterfactual evolution of a dynamical system under unseen interventions by leveraging the factual dynamics reconstructed through physics-informed inverse learning and the associated imperfect physical model. The central premise is that state-transition differences extracted from the reconstructed factual trajectory and intervention-induced deviations share a common dynamical structure: both characterize how a difference between two system states evolves over time. This correspondence provides a basis for extracting response sensitivity information from factual dynamics and transferring it to counterfactual evolution. We extract state-transition information from a frozen PINN to identify corrections to the response sensitivity of the physical evolution operator, and subsequently incorporate these corrections into the nonlinear propagation of intervention-induced state deviations.

\begin{figure*}[!t]
\centering
\includegraphics[width=\textwidth]{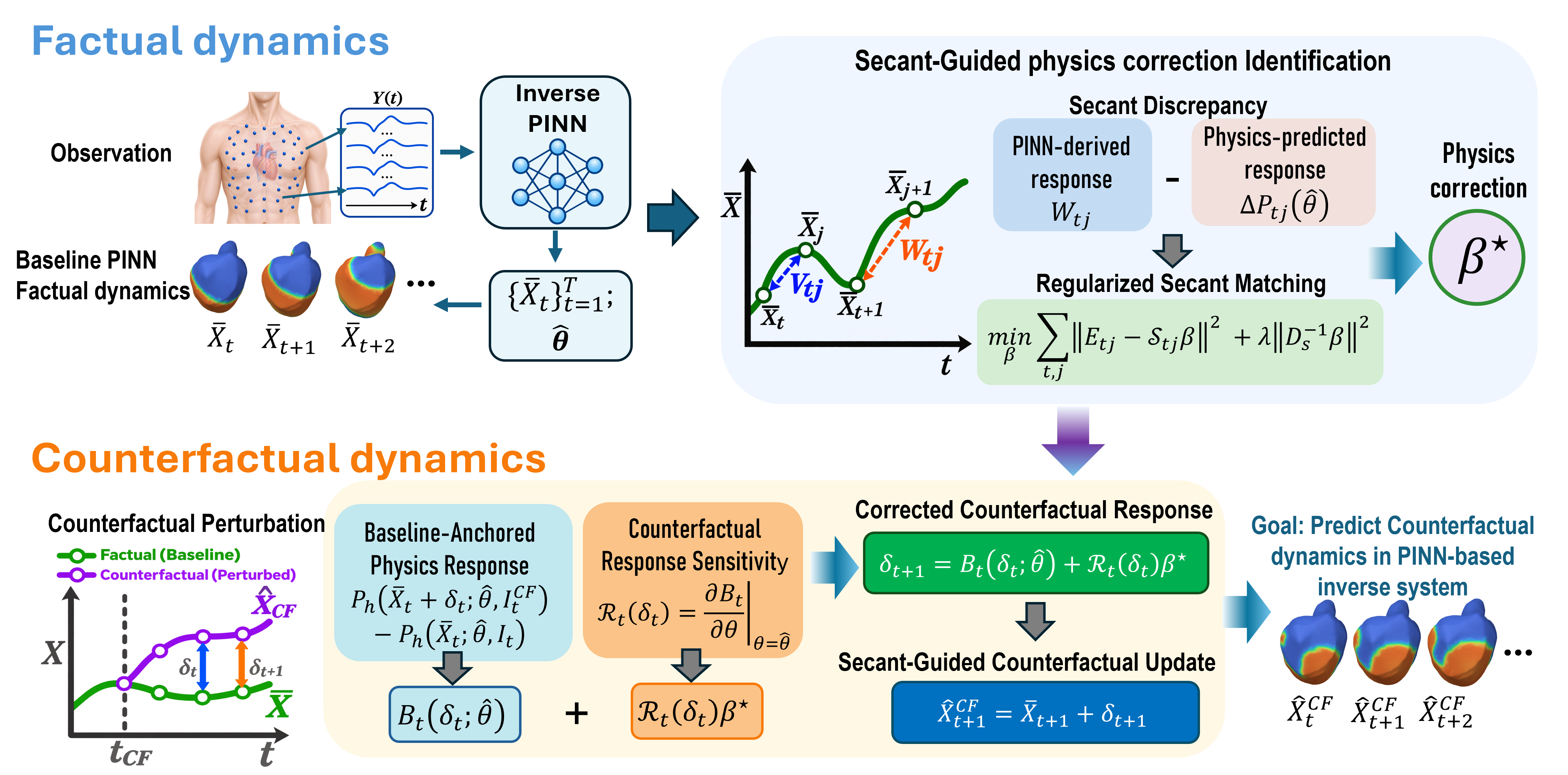}
\caption{Overview of secant-guided counterfactual evolution (SGCE). Factual observations are used to reconstruct the reference trajectory and estimate physical parameters with an inverse PINN. Differences between reconstructed and physics-predicted output secants identify a shared parameter correction $\beta^\star$. During counterfactual inference, the nonlinear physics response $B_t$ and its parameter sensitivity $\mathcal R_t$ are evaluated at the current deviation and prescribed stimulation input. The fixed correction updates the deviation, which is added to the frozen factual successor to obtain the counterfactual prediction.}
\label{fig:sgce_overview}
\end{figure*}

Fig.~\ref{fig:sgce_overview} illustrates the proposed SGCE framework, which consists of two stages: secant-guided response sensitivity identification from factual dynamics and counterfactual dynamics prediction. In the first stage, an inverse PINN reconstructs the factual trajectory $\bar{X}$ from indirect observations while jointly identifying the physical parameters $\hat{\theta}$. State-transition secants 
are extracted from the reconstructed factual trajectory, and their discrepancies with the corresponding physics-predicted responses are used to identify a shared correction $\beta^\star$ to the response sensitivity of the physical evolution operator. In the second stage, given an unseen intervention, the nonlinear physical response and its parameter sensitivity are evaluated at the evolving counterfactual state. The identified correction $\beta^\star$ is incorporated into the propagation of intervention-induced deviations $\delta_t$, which are subsequently added to the reconstructed factual states to obtain the counterfactual trajectory $\widehat{X}^{\mathrm{CF}}$. The entire counterfactual prediction process requires neither additional observations nor PINN retraining.

\subsection{Physics-Informed Inverse Reconstruction}
\label{subsec:inverse}

Consider a dynamical system whose state at continuous time $\tau$ is denoted by $X(\tau)\in\mathbb R^n$, where $n$ is the dimension of the system state. The available governing physical equations describing the temporal evolution of the system are expressed as
\begin{equation}
    \frac{\mathrm d X(\tau)}{\mathrm d\tau}
    =F\big(X(\tau),I(\tau);\theta\big),
    \label{eq:physics}
\end{equation}
where $F$ denotes the governing physical operator that determines the instantaneous rate of change of the system state, $I(\tau)$ denotes the external input that drives or perturbs the system dynamics at time $\tau$, and $\theta\in\Theta\subseteq\mathbb R^m$ denotes the physical parameter vector, and $\Theta$ is a physically admissible parameter set. In practice, uncertainties in the physical parameters and limitations of the governing equations may lead to discrepancies between the modeled and actual system dynamics.

In an inverse problem, the system state $X(\tau)$ of interest is not directly observable and must be inferred from indirect measurements $Y(\tau)$. The relationship between the underlying system state and the observable measurements is characterized by an observation operator $\mathcal H$:
\begin{equation}
    Y(\tau)=\mathcal H\big(X(\tau)\big)+\varepsilon(\tau),
    \label{eq:observation}
\end{equation}
where $Y(\tau)\in\mathbb R^p$ denotes the observable quantities, $\mathcal H:\mathbb R^n\rightarrow\mathbb R^p$ maps the system state to the observation space, and $\varepsilon(\tau)$ represents measurement noise. The objective of inverse learning is to reconstruct the underlying dynamics $X(\tau)$ from the observed measurements $Y(\tau)$ by leveraging the available governing physics in Eq. \eqref{eq:physics}. The observation operator $\mathcal H$ is generally not injective, meaning that different system states may produce similar or even identical observations. Consequently, reconstructing the underlying dynamics and identifying the physical parameters from indirect measurements is generally an ill-posed inverse problem.

We employ a PINN to reconstruct the unobserved state trajectory while incorporating the available governing equations as a soft constraint \cite{raissi2019pinn}. Let $\mathcal N_\psi$ denote the PINN with trainable network parameters $\psi$, whose output approximates the system state $X(\tau)$ at time $\tau$. Given the observations collected under the factual input $I^0$, the PINN jointly reconstructs the underlying dynamics and estimates the physical parameters by solving

\begin{equation}
\begin{aligned}
    (\hat\psi,\hat\theta)\in
\arg\min_{\psi\in\mathbb R^{d_\psi},\,\theta\in\Theta}
    \big\{&\mathcal L_{\mathrm{obs}}(\psi)
    +\lambda_p\mathcal L_{\mathrm{phy}}(\psi,\theta)\big\},
\end{aligned}
\label{eq:pinn}
\end{equation}
with
\begin{align}
    \mathcal L_{\mathrm{obs}}(\psi)
    &=\frac{1}{|\mathcal T_o|}\sum_{\tau\in\mathcal T_o}
    \|\mathcal H(\mathcal N_\psi(\tau))-Y(\tau)\|_2^2,
    \label{eq:obs_loss}\\
    \mathcal L_{\mathrm{phy}}(\psi,\theta)
    &=\frac{1}{|\mathcal T_p|}\sum_{\tau\in\mathcal T_p}
    \|\mathcal R_\psi(\tau;\theta)\|_2^2,
    \label{eq:phy_loss}\\
    \mathcal R_\psi(\tau;\theta)
    &=\partial_\tau\mathcal N_\psi(\tau)
    -F\big(\mathcal N_\psi(\tau),I^0(\tau);\theta\big).
    \label{eq:residual}
\end{align}
Here, $\mathcal T_o$ and $\mathcal T_p$ denote the sets of time instances at which the observation loss and physics loss are evaluated, respectively. $\lambda_p$ balances the physics and observation losses. The output of inverse PINN training is the reconstructed factual trajectory $\bar X(\tau)=\mathcal N_{\hat\psi}(\tau)$ and the identified parameter set $\hat\theta$ of the physics system. The subsequent procedure holds both $\bar X(\tau)$ and $\hat{\theta}$ fixed and does not require retraining the PINN.

Let $\tau_t=\tau_0+th$ denote a sequence of equally spaced evaluation times, with $h$ the temporal interval, and let $\bar X_t=\bar X(\tau_t)$ for $t=0,\ldots,T$. Although the physics loss encourages agreement with Eq.~\eqref{eq:physics}, it does not enforce exact equality between the reconstructed trajectory and a numerical solution generated by the identified physical model. Such discrepancies may arise from the ill-posed nature of inverse problems, model inadequacy, and numerical discretization. More importantly, the PINN is trained to reconstruct the factual dynamics under the original input instead of characterizing the system's response to unseen interventions. Consequently, even when the inverse PINN accurately reconstructs the factual dynamics, the identified physical parameters $\hat{\theta}$ may not adequately characterize the system's response to unseen interventions, leading to inaccurate counterfactual predictions. This distinction motivates a separate identification stage directed toward perturbation dynamics.

\subsection{Problem Formulation: Counterfactual Dynamics Prediction}
\label{subsec:problem}

We describe the true evolution over a temporal interval $h$ by an unknown state-transition operator $\mathcal G_h$,
\begin{equation}
    X^\mathrm{F}_{t+1}=\mathcal G_h(X^\mathrm{F}_t,I_t),
    \label{eq:true_flow}
\end{equation}
where $X_t^\mathrm{F}$ is the factual state and $I_t$ denotes the original external input over $[\tau_t,\tau_{t+1})$, with $I_t=0$ in the absence of external input. 
Let $P_h(X;\theta,I)$ denote the physics-based evolution operator that approximates the unknown true evolution operator $\mathcal G_h$. Given the current state $X_t$, the next state is predicted as
\begin{equation}
    \widehat X_{t+1}=P_h(X_t;\hat{\theta},I_t).
\end{equation}
The physical evolution operator $P_h$ is obtained by temporally discretizing the governing physical equations in Eq.\eqref{eq:physics}. For example, under a single explicit Euler step, $P_h(X;\theta,I)=X+hF(X,I;\theta)$, where $h$ is the temporal step size. Due to uncertainties in the identified physical parameters $\hat{\theta}$ and potential model bias, the predictions generated by $P_h$ may deviate from the true system evolution governed by $\mathcal G_h$.


Suppose an intervention modifies the original external input as $I_t^{\mathrm{CF}}=I_t+\Delta I_t$ starting at time index $t^\prime$, where $\Delta I_t$ denotes the prescribed intervention. Starting from the same pre-intervention state $X_{t^\prime}^{\mathrm{CF}}=X_{t^\prime}^{\mathrm{F}}$, the counterfactual dynamics evolve according to
\begin{equation}
    X_{t+1}^{\mathrm{CF}}=\mathcal G_h(X_t^{\mathrm{CF}},I_t^{\mathrm{CF}}), \quad t\geq t^\prime,
    \label{eq:cf_true}
\end{equation}
Our objective is to predict the counterfactual dynamics without access to observations under the modified input. To this end, we define the true intervention-induced deviation $\delta_t^\star=X_t^{\mathrm{CF}}-X_t^\mathrm{F}$ and its estimated counterpart $\delta_t=\widehat X_t^{\mathrm{CF}}-\bar X_t$.
Since the true factual state $X_t^\mathrm{F}$ is unavailable, the reconstructed factual state $\bar X_t$ serves as its approximation in estimating the intervention-induced deviation. Subtracting the factual transition Eq.~\eqref{eq:true_flow} from Eq.~\eqref{eq:cf_true} yields the exact deviation dynamics
\begin{equation}
\begin{aligned}
    \delta_{t+1}^\star={}&\mathcal G_h(X_t^\mathrm{F}+\delta_t^\star,I_t^{\mathrm{CF}})-\mathcal G_h(X_t^\mathrm{F},I_t).
\end{aligned}
\label{eq:true_deviation}
\end{equation}
For any time step $t\in\{t^\prime,\ldots,T-1\}$ at which no additional external input is applied ($I_t^{\mathrm{CF}}=I_t$), a first-order state-space expansion of Eq.~\eqref{eq:true_deviation} gives
\begin{align}
    \delta_{t+1}^\star
    &=J_{\star,t}\delta_t^\star
    +O(\|\delta_t^\star\|_2^2),\label{eq:true_lin}\\
    J_{\star,t}&=\left.\frac{\partial\mathcal G_h(X,I_t)}{\partial X}
    \right|_{X=X_t^\mathrm{F}} \nonumber
\end{align}
Eq. \eqref{eq:true_lin} reveals that the accuracy of counterfactual deviation propagation depends on how accurately the state sensitivity of the evolution operator is characterized. However, accurate factual reconstruction does not necessarily guarantee accurate state sensitivity, particularly along state directions that are not observed in the factual dynamics. This motivates us to exploit the state-transition differences embedded in the reconstructed factual trajectory to improve the response sensitivity of the physical evolution operator. When an additional external input is applied ($I_t^{\mathrm{CF}}\neq I_t$), its contribution must also be accounted for, as described in the subsequent counterfactual propagation formulation.

Since the true evolution operator $\mathcal G_h$ is unknown, its state Jacobian $J_{\star,t}$ cannot be directly computed. However, by comparing differences between neighboring factual states with differences between their subsequent states under the same external input, we can extract information about how state deviations evolve over time. Our method leverages the sensitivity of physics-predicted state-transition differences with respect to the physical parameters $\theta$ to identify a correction that reduces the discrepancy between the reconstructed and physics-predicted responses. The identified correction is subsequently incorporated into the propagation of intervention-induced deviations for counterfactual prediction.

{
\subsection{Trajectory-Informed Jacobian Completion}
\label{subsec:completion}

We first consider an unrestricted Jacobian completion formulation to demonstrate that the state Jacobian information can be extracted from the reconstructed factual trajectory. For each reference time index $t$, we select a set $\mathcal N_t$ of neighboring state-transition pairs. A candidate index $j\in\mathcal N_t$ must satisfy three conditions: both states have available successors, $\bar X_j$ and $\bar X_t$ are sufficiently close in the state space, and their corresponding external inputs are identical, i.e., $I_j=I_t$. Note that the proximity is measured by the similarity between system states rather than the temporal distance between their time indices. The last requirement isolates state-induced differences from differences caused by external forcing. 
For every selected pair, define the input and output secants as
\begin{align}
    V_{tj}&=\bar X_j-\bar X_t,\label{eq:V_pair}\\
    W_{tj}&=\bar X_{j+1}-\bar X_{t+1}.\label{eq:W_pair}
\end{align}
Thus, $W_{tj}$ denotes the difference between the successor states $\bar X_{j+1}$ and $\bar X_{t+1}$ of the two input states $\bar X_j$ and $\bar X_t$, respectively. 
A first-order Taylor expansion of the true evolution operator $\mathcal G_h$ around the reconstructed factual state $\bar X_t$ gives
\begin{equation}
    W_{tj}=J_{G,t}V_{tj}+q_{tj},
    \label{eq:secant_approx}
\end{equation}
where $J_{G,t}$ denotes the Jacobian of $\mathcal G_h(\cdot,I_t)$ with respect to the system state, evaluated at $\bar X_t$. The error term $q_{tj}$ accounts for the Taylor remainder of order $O(\|V_{tj}\|_2^2)$, assuming a twice continuously differentiable evolution operator, and the inaccuracies in the reconstructed factual states and their successors.

To estimate the Jacobian $J_{G,t}$ using multiple state-transition differences, we organize the $k_t=|\mathcal N_t|$ secant pairs into two matrices:
\begin{equation}
\begin{aligned}
    V_t&=[V_{tj}]_{j\in\mathcal N_t}\in\mathbb R^{n\times k_t},\\
    W_t&=[W_{tj}]_{j\in\mathcal N_t}\in\mathbb R^{n\times k_t}.
\end{aligned}
\label{eq:VW}
\end{equation}
The resulting matrices satisfy the approximate secant relationship $J_{G,t}V_t\approx W_t$. Since the true Jacobian $J_{G,t}$ is unknown, we use the state Jacobian of the physical evolution operator $P_h$ as its approximation:
\begin{equation}
    J_{P,t}=\left.\frac{\partial P_h(X;\hat\theta,I_t)}{\partial X}
    \right|_{X=\bar X_t}.
    \label{eq:J_P}
\end{equation}
For instance, under a single explicit Euler step, the Jacobian of the physical evolution operator is given by $J_{P,t}=\mathbb I_n+h\partial_X F(\bar X_t,I_t;\hat\theta)$, where $\mathbb I_n$ denotes the $n\times n$ identity matrix and $\partial_X F$ denotes the Jacobian of the governing physical operator $F$ with respect to the system state, evaluated at $\bar X_t$. The resulting $J_{P,t}$ characterizes how small perturbations in the current state propagate to the next time step according to the identified physical model. 

Motivated by the classical least-change secant principle \cite{dennis1979secant}, we consider the constrained completion problem
\begin{equation}
\begin{aligned}
    J_t^\star=\arg\min_{J\in\mathbb R^{n\times n}}\quad
    &\|J-J_{P,t}\|_F^2\\
    \text{subject to}\quad&JV_t=W_t.
\end{aligned}
\label{eq:completion}
\end{equation}
The objective preserves the physical Jacobian wherever the data do not require a change, while the constraint introduces the directional information extracted from the inverse factual reconstruction. When the secant constraints are compatible, Eq.~\eqref{eq:completion} admits a closed-form solution:
\begin{equation}
    J_t^\star=J_{P,t}+\underbrace{(W_t-J_{P,t}V_t)V_t^\dagger}_{K_t^{\mathrm{g}}},
    \label{eq:global_K}
\end{equation}
where $V_t^\dagger$ denotes the Moore--Penrose pseudoinverse of $V_t$. The second term, denoted by $K_t^{\mathrm{g}}$, represents the correction to the physical Jacobian $J_{P,t}$. This correction satisfies $K_t^{\mathrm{g}}V_t=W_t-J_{P,t}V_t$ while minimizing its Frobenius norm, thereby incorporating the secant information from $V_t$ and $W_t$ with the smallest possible modification to the original physical Jacobian. If the secant constraints cannot be simultaneously satisfied, the constrained problem is relaxed to a least-squares problem, for which Eq.~\eqref{eq:global_K} provides the minimum-Frobenius-norm correction. 


The major limitation of Eq.~\eqref{eq:global_K} is that the estimated correction is restricted to the state directions spanned by the factual secants. Specifically, let $\Pi_t=V_tV_t^\dagger$. Then $K_t^{\mathrm{g}}(\mathbb I_n-\Pi_t)=0$, and
\begin{equation}
    \operatorname{rank}(K_t^{\mathrm{g}})
    \leq\operatorname{rank}(V_t)\leq k_t.
    \label{eq:rank}
\end{equation}
Since the secants are extracted from a single factual trajectory, they may provide insufficient information about the state directions induced by unseen interventions. Consequently, even if the estimated Jacobian accurately satisfies the factual secant constraints, it may still inadequately characterize the evolution of intervention-induced deviations. Furthermore, the unrestricted estimation of $K_t^{\mathrm{g}}$ does not explicitly account for the structure of the governing physical equations and may introduce nonphysical couplings between state variables. These limitations motivate us to identify a set of physically meaningful correction directions guided by the governing physical equations, and to estimate their corresponding coefficients using the secant information extracted from the reconstructed factual dynamics. This transforms the unrestricted estimation of a high-dimensional Jacobian correction matrix into a low-dimensional, physics-structured correction problem.
}

\subsection{Secant-Guided Physics Correction Identification}
\label{subsec:structured}


The Jacobian completion in Eq.~\eqref{eq:global_K} seeks to explain the discrepancy between the reconstructed output difference $W_{tj}$ and the physics-predicted output difference $J_{P,t}V_{tj}$ through the correction term $K_t^{\mathrm{g}}V_{tj}$. However, directly estimating the correction matrix $K_t^{\mathrm{g}}$ without considering the underlying physical structure suffers from the limitations discussed in Eq.~\eqref{eq:rank}. To address these limitations, we seek a set of physically meaningful correction directions derived from the governing physical equations. Specifically, since the physical Jacobian depends on the physical parameters $\theta$, its partial derivatives with respect to individual parameters provide a natural set of correction directions. Instead of estimating each element of the correction matrix independently, we estimate the coefficients associated with these directions using the reconstructed factual secants. These coefficients are collected into a shared correction vector $\beta\in\mathbb R^m$, where $m$ is the number of physical parameters. The following two steps formulate these physics-guided correction directions using nonlinear secants and identify their corresponding coefficients $\beta$ from the reconstructed factual dynamics.

\subsubsection{Parameter Sensitivity of Nonlinear Secants}
\label{subsubsec:nonlinear_secant}
The reconstructed factual trajectory encodes information not only about the temporal evolution of individual system states but also about how differences between states evolve under the governing physical dynamics. To identify the shared correction coefficients $\beta\in\mathbb R^m$ from this information, we consider pairs of factual state transitions under identical external inputs ($I_j=I_t$). This condition isolates the dynamical response associated with state differences, allowing $\beta$ to be identified by matching the physics-predicted responses with those extracted from the reconstructed factual trajectory.



Given the same external input, the physical evolution operator $P_h$ advances both $\bar X_t$ and $\bar X_j$ over the temporal interval $h$. The product $J_{P,t}V_{tj}$ provides a first-order approximation of the difference between the two evolved states, characterizing how the initial state difference $V_{tj}$ propagates according to the identified physical model. However, the accuracy of this approximation depends on the proximity between $\bar X_t$ and $\bar X_j$ in the state space.

To preserve the nonlinear characteristics of the underlying physical dynamics and characterize the evolution of finite state differences, we directly evaluate the one-step evolution of the factual states $\bar X_t$ and $\bar X_j$ using the physical evolution operator $P_h$. The difference between the resulting states defines the nonlinear secant:
\begin{equation}
    \Delta P_{tj}(\theta)=P_h(\bar X_j;\theta,I_t)-P_h(\bar X_t;\theta,I_t).
\end{equation}

where $\Delta P_{tj}(\theta)$ is the physical model's prediction of the same successor-state difference measured by $W_{tj}$. For a twice continuously differentiable state update, Taylor expansion in $V_{tj}$ gives
\begin{equation}
    \Delta P_{tj}(\theta)
    =J_{P,t}(\theta)V_{tj}+O(\|V_{tj}\|_2^2),
    \label{eq:physical_secant_local_bridge}
\end{equation}
where $J_{P,t}(\theta)=\partial_XP_h(\bar X_t;\theta,I_t)$ and $J_{P,t}(\hat\theta)=J_{P,t}$ from Section~\ref{subsec:completion}. This provides the bridge to Jacobian completion: $J_{P,t}V_{tj}$ is the local linear prediction of the evolved state difference, whereas $\Delta P_{tj}(\hat\theta)$ evaluates that difference using the full nonlinear solver. They agree to first order for small $V_{tj}$, but are generally not equal for finite differences.



We therefore replace the local physical response in the fitting target by its nonlinear counterpart: the deficit $W_{tj}-J_{P,t}V_{tj}$ becomes $W_{tj}-\Delta P_{tj}(\hat\theta)$. This retains the response-matching purpose of Section~\ref{subsec:completion} while avoiding a state-space truncation of the known physics. 
Unlike conventional Jacobian completion, which relies on the first-order state-space approximation $J_{P,t}V_{tj}$ and therefore requires $\bar X_j$ and $\bar X_t$ to be sufficiently close, the nonlinear secant directly evaluates state-transition differences while preserving the full nonlinear dependence of the physical evolution operator on the system state. This relaxes the state-space proximity requirement, potentially allowing SGCE to exploit a broader range of factual state-transition pairs for correction identification.



The subsequent objective is to identify physically meaningful correction directions and their corresponding coefficients $\beta$ to compensate for this discrepancy while retaining the nonlinear dynamics of the physical evolution operator.

We now seek a common parameter correction that makes this physical output difference agree with its reconstructed counterpart across the selected pairs:
\begin{equation}
    \boxed{W_{tj}\approx\Delta P_{tj}(\hat\theta+\beta).}
    \label{eq:W_effective}
\end{equation}

Holding the reconstructed states and inputs fixed, we expand only the parameter dependence of $\Delta P_{tj}$ about $\hat\theta$:
\begin{equation}
\begin{aligned}
    \Delta P_{tj}(\hat\theta+\beta)
    ={}&\Delta P_{tj}(\hat\theta)+\mathcal S_{tj}\beta+O(\|\beta\|_2^2),
\end{aligned}
\label{eq:param_taylor}
\end{equation}
where
\begin{equation}
\begin{aligned}
    \mathcal S_{tj}
    &:={\left.\frac{\partial\Delta P_{tj}(\theta)}{\partial\theta}
    \right|_{\hat\theta}}\\
    &=\left.\frac{\partial P_h(\bar X_j;\theta,I_j)}{\partial\theta}
    \right|_{\hat\theta}
    -\left.\frac{\partial P_h(\bar X_t;\theta,I_t)}{\partial\theta}
    \right|_{\hat\theta}.
\end{aligned}
\label{eq:S}
\end{equation}
Thus $\mathcal S_{tj}\in\mathbb R^{n\times m}$ measures the sensitivity of the physics-predicted output difference to the physical parameters. It is computed by differentiating the numerical solver. This gives the response-matching relation
\begin{equation}
    \boxed{W_{tj}\approx\Delta P_{tj}(\hat\theta)
    +\mathcal S_{tj}\beta.}
    \label{eq:E_linear}
\end{equation}
The complete nonlinear state secant is retained; no state-space Taylor approximation of $P_h$ is required. This relation assumes a shared effective correction with sufficiently small remaining response differences and a valid first-order parameter approximation. Reconstruction and model errors can still contribute to the discrepancy; the common-correction assumption and its error terms are detailed in Appendix~\ref{app:shared_correction}.

\subsubsection{Identification of the Shared Correction}
\label{subsubsec:joint}
Define the secant discrepancy
\begin{equation}
    E_{tj}=W_{tj}-\Delta P_{tj}(\hat\theta).
    \label{eq:E}
\end{equation}
This is the difference between the successor-state separation reconstructed from the factual trajectory and the separation predicted by the nonlinear physical solver. The identification objective asks the parameter correction to explain this difference.
We identify one correction from all admissible factual pairs $\mathcal A=\{(t,j):j\in\mathcal N_t\}$ by solving
\begin{equation}
\begin{aligned}
    \beta^\star=\arg\min_{\hat\theta+\beta\in\Theta}\quad
    &\sum_{(t,j)\in\mathcal A}
    \|E_{tj}-\mathcal S_{tj}\beta\|_2^2\\
    &+\lambda_s\|D_s^{-1}\beta\|_2^2.
\end{aligned}
\label{eq:beta_opt}
\end{equation}
The data term asks the parameter-induced response correction $\mathcal S_{tj}\beta$ to explain the observed discrepancy $E_{tj}$. Here $D_s$ is a fixed positive diagonal matrix of parameter scales, $\lambda_s\geq0$ controls regularization, and $\Theta$ enforces physical admissibility of the effective parameters. 

Solving Eq.~\eqref{eq:beta_opt} yields a shared correction vector $\beta^\star$ that accounts for discrepancies between the reconstructed and physics-predicted state-transition differences across the factual trajectory. Since $\beta^\star$ is identified by matching the evolution of state differences, the resulting $\hat\theta+\beta^\star$ may still deviate from the true physical parameters. The identified $\beta^\star$ is subsequently transferred to counterfactual prediction, where its contribution to the evolution of intervention-induced deviations is determined by the parameter sensitivities evaluated at each evolving counterfactual state under the prescribed external input. The detailed propagation formulation is presented in Section~\ref{subsec:propagation}.


\subsection{Secant-Guided Counterfactual Dynamics Prediction}
\label{subsec:propagation}


In the preceding section, we identified a shared correction vector $\beta^\star$ from the reconstructed factual dynamics by matching the reconstructed and physics-predicted state-transition differences. We now extend the application of this correction from factual dynamics to counterfactual prediction under unseen external inputs. The key idea is to retain the nonlinear physical evolution operator $P_h$ and incorporate the contribution of $\beta^\star$ into its prediction of intervention-induced dynamical responses. During counterfactual propagation, $\beta^\star$ remains fixed, while its contribution is evaluated according to the evolving system state and the prescribed intervention.

Let $\widehat X_t^{\mathrm{CF}}$ denote the predicted counterfactual state and $\bar X_t$ the frozen reconstructed factual state. We propagate their difference, the estimated intervention-induced deviation:
\begin{equation}
\begin{aligned}
    \delta_t&:=\widehat X_t^{\mathrm{CF}}-\bar X_t,\\
    \delta_{t+1}&:=\widehat X_{t+1}^{\mathrm{CF}}-\bar X_{t+1}.
\end{aligned}
\label{eq:cf_deviation_definitions}
\end{equation}
Here $\delta_t\in\mathbb R^n$ is the separation between the counterfactual and factual states before the current update, and $\delta_{t+1}\in\mathbb R^n$ is their separation after one update. Similar to the factual secants $V_{tj}$ and $W_{tj}$ defined in Eqs.~\eqref{eq:V_pair}--\eqref{eq:W_pair}, $\delta_t$ and $\delta_{t+1}$ represent the differences between two system states before and after one-step evolution, respectively. This correspondence establishes the connection between factual secant-based correction identification and counterfactual deviation propagation:
\[
    V_{tj}\longleftrightarrow\delta_t,
    \qquad
    W_{tj}\longleftrightarrow\delta_{t+1}.
\]
During the identification of $\beta^\star$, both $V_{tj}$ and $W_{tj}$ are available from the reconstructed factual trajectory. During counterfactual inference, however, only the current state deviation $\delta_t$ is available at each time step, and the subsequent deviation $\delta_{t+1}$ must be predicted using the physical evolution operator and the identified correction $\beta^\star$. Unlike the same-input factual pairs, the counterfactual and factual updates may receive different stimulation profiles, $I_t^{\mathrm{CF}}$ and $I_t$, which the response operator below includes explicitly.


The correction vector $\beta^\star$ identified in Eq.~\eqref{eq:beta_opt} remains fixed throughout counterfactual propagation, while its contribution is evaluated at each time step according to the current factual and counterfactual states and their respective external inputs. Direct propagation using the physical evolution operator $P_h$ may accumulate discrepancies from the reconstructed factual trajectory, even in the absence of an intervention. These discrepancies may interfere with the prediction of the actual intervention-induced response. To separate the intervention-induced deviation from this model drift, we use the reconstructed factual state $\bar X_t$ as a reference at each time step, predict the subsequent deviation $\delta_{t+1}$, and incorporate it into the reconstructed factual successor $\bar X_{t+1}$ to obtain the counterfactual prediction.



Following the nonlinear secant formulation in Section~\ref{subsec:structured}, we characterize the one-step evolution of the state deviation between the counterfactual and factual trajectories through the nonlinear physics-based deviation operator:
\begin{equation}
\begin{aligned}
    B_t(\delta;\theta)={}&P_h(\bar X_t+\delta;\theta,I_t^{\mathrm{CF}})-P_h(\bar X_t;\theta,I_t).
\end{aligned}
\label{eq:B}
\end{equation}
Here, $I_t$ denotes the original external input associated with the factual dynamics, and $I_t^{\mathrm{CF}}=I_t+\Delta I_t$ denotes the modified external input incorporating the prescribed intervention $\Delta I_t$. The first term predicts the evolution of the counterfactual state $\bar X_t+\delta$ under the modified input, while the second term predicts the evolution of the factual state $\bar X_t$ under the original input. Their difference characterizes the combined effect of the existing state deviation $\delta$ and the additional external input $\Delta I_t$ on the subsequent state deviation.
Both evaluations of $P_h$ adopt the physical parameters $\hat\theta$ identified by the inverse PINN from factual observations. The counterfactual state is constructed by adding the current estimated deviation $\delta_t$ to the reconstructed factual state $\bar X_t$. The resulting $B_t(\delta_t;\hat\theta)$ provides a baseline prediction of the subsequent state deviation using the physical evolution operator with parameters identified through factual PINN learning.

With the baseline prediction of the state deviation established, we next formulate how the correction $\beta^\star$ identified from factual dynamics contributes to deviation propagation and how the resulting deviations are used to reconstruct the counterfactual trajectory.

\subsubsection{Incorporating Physics-Guided Correction into Deviation Evolution}
For a fixed current counterfactual deviation $\delta$, define the nonlinear response sensitivity
\begin{equation}
\begin{aligned}
    \mathcal R_t(\delta)
    &:=\left.\frac{\partial B_t(\delta;\theta)}{\partial\theta}
    \right|_{\theta=\hat\theta}\\
    &=\left.\partial_\theta P_h(\bar X_t+\delta;\theta,I_t^{\mathrm{CF}})
    \right|_{\hat\theta}\\
    &\quad-\left.\partial_\theta P_h(\bar X_t;\theta,I_t)
    \right|_{\hat\theta}.
\end{aligned}
\label{eq:response_sensitivity}
\end{equation}
Here, $\mathcal R_t(\delta)\in\mathbb R^{n\times m}$ is a response sensitivity. 
Holding the counterfactual state deviation $\delta$ and external inputs $I_t$ and $I_t^{\mathrm{CF}}$ fixed, we perform a first-order Taylor expansion of the nonlinear deviation operator $B_t(\delta;\theta)$ with respect to the physical parameters $\theta$ around the PINN-identified parameters $\hat\theta$. Assuming that $B_t$ is twice continuously differentiable with respect to $\theta$, we obtain
\begin{equation}
\begin{aligned}
    B_t(\delta;\hat\theta+\beta)
    ={}&B_t(\delta;\hat\theta)
    +\mathcal R_t(\delta)\beta\\
    &+O(\|\beta\|_2^2).
\end{aligned}
\label{eq:nonlinear_update}
\end{equation}



Dropping the second-order parameter remainder and applying the shared correction $\beta^\star$ from Eq.~\eqref{eq:beta_opt} yields the implemented update:
\begin{equation}
\boxed{\begin{aligned}
    \delta_{t+1}={}&B_t(\delta_t;\hat\theta)+\mathcal R_t(\delta_t)\beta^\star.
\end{aligned}}
\label{eq:response_update}
\end{equation}

The first term represents the nonlinear physics-predicted deviation using the PINN-identified physical parameters $\hat\theta$, while the second term represents the first-order response correction associated with $\beta^\star$. As shown in Eq.~\eqref{eq:response_sensitivity}, $\mathcal R_t(\delta_t)$ is computed by differentiating the physical evolution operator $P_h$ with respect to $\theta$ at $\hat\theta$, while keeping the reconstructed factual state, current deviation $\delta_t$, and external inputs fixed. Therefore, the computation of $\mathcal R_t(\delta_t)$ requires neither differentiation through the inverse PINN nor backpropagation through previous counterfactual evolution steps.

The correction $\beta^\star$ is incorporated through the parameter sensitivity $\mathcal R_t(\delta_t)$ without directly replacing the identified physical parameters $\hat\theta$. The computation of $\mathcal R_t(\delta_t)$ follows the same principle as $\mathcal S_{tj}$ in Eq.~\eqref{eq:S}. The difference is that $\mathcal S_{tj}$ is evaluated between two reconstructed factual states, while $\mathcal R_t(\delta_t)$ is evaluated between the factual and counterfactual states under their respective external inputs.
For identical inputs and sufficiently small state deviations, $\mathcal R_t(\delta)\beta=K_t(\beta)\delta+O(\|\beta\|_2\|\delta\|_2^2)$ recovers the local structured Jacobian action, with $K_t(\beta)$ and the exact integral relationship derived in Appendix~\ref{app:jacobian_bridge}.


The transfer of the identified correction $\beta^\star$ from factual to counterfactual dynamics assumes that a common correction can account for the discrepancies between the actual and physics-predicted responses under both factual and counterfactual conditions. This requires the first-order parameter approximation to remain accurate and the remaining response discrepancies to be sufficiently small, as discussed in Appendix~B. During counterfactual propagation, $\beta^\star$ remains fixed, while $\mathcal R_t(\delta_t)$ is recomputed at each time step according to the current state deviation and external inputs. The predicted deviation $\delta_{t+1}$ is subsequently combined with the reconstructed factual state $\bar X_{t+1}$ to recover the counterfactual state. 

\subsubsection{Counterfactual Trajectory Reconstruction}

Given the predicted state deviation $\delta_{t+1}$ from Eq.~\eqref{eq:response_update}, the counterfactual state at time step $t+1$ is reconstructed as
\begin{equation}
    \boxed{\widehat X_{t+1}^{\mathrm{CF}}
    =\bar X_{t+1}+\delta_{t+1}.}
    \label{eq:final_update}
\end{equation}

At the onset of the intervention $t^\prime$, the counterfactual and reconstructed factual states are identical, i.e., $\delta_{t^\prime}=0$ and $\widehat X_{t^\prime}^{\mathrm{CF}}=\bar X_{t^\prime}$. Eqs.~\eqref{eq:response_update} and \eqref{eq:final_update} are then applied recursively for $t=t^\prime,\ldots,T-1$ to predict the counterfactual trajectory. Throughout this process, the reconstructed factual trajectory $\bar X$, the PINN-identified physical parameters $\hat\theta$, and the correction coefficients $\beta^\star$ remain fixed. The response sensitivity $\mathcal R_t(\delta_t)$ is evaluated at each time step according to the current state deviation and the prescribed external inputs. The entire counterfactual trajectory is predicted without additional observations or PINN retraining.

The proposed formulation also ensures exact consistency with the reconstructed factual dynamics in the absence of intervention. Specifically, if $I_t^{\mathrm{CF}}=I_t$ for all $t\in\{t^\prime,\ldots,T-1\}$, then $B_t(0;\theta)=0$ for any $\theta$, and consequently both $B_t(0;\hat\theta)$ and $\mathcal R_t(0)\beta^\star$ vanish. Starting from $\delta_{t^\prime}=0$, recursive application of Eq.~\eqref{eq:response_update} yields $\delta_t=0$ and hence $\widehat X_t^{\mathrm{CF}}=\bar X_t$ throughout the reconstructed factual horizon. This property prevents model drift from the reconstructed factual trajectory in the absence of intervention. 

The proposed SGCE framework enables counterfactual dynamics prediction using only the reconstructed factual trajectory and the physical parameters identified through inverse PINN learning. The correction coefficients $\beta^\star$ are identified from factual state-transition differences and subsequently incorporated into the nonlinear evolution of intervention-induced deviations. Throughout counterfactual propagation, the reconstructed factual trajectory, the identified physical parameters $\hat\theta$, and the correction coefficients $\beta^\star$ remain fixed, without requiring additional observations or PINN retraining. Algorithm~\ref{alg:training_inference} summarizes the two stages. Inverse training and sensitivity identification use factual data only; the resulting quantities are reused for each prescribed intervention.



%

\begin{algorithm}[!t]

\caption{{Secant-Guided Counterfactual Learning and Inference}}
\label{alg:training_inference}
\small
\begin{algorithmic}[1]
\Require Factual observations $Y$, inputs $\{I_t\}$, solver $P_h$, time grid $\{\tau_t\}_{t=0}^{T}$, admissible set $\Theta$, and $\lambda_p,\lambda_s,D_s$.
\Ensure Frozen factual reconstruction, shared correction $\beta^\star$, and predicted counterfactual trajectory.
\Statex \textbf{Phase I: Inverse training and sensitivity identification}
\State Train the inverse PINN using~\eqref{eq:pinn}:
\Statex \hspace{\algorithmicindent}$\displaystyle
 (\hat\psi,\hat\theta)\in\arg\min_{\psi,\theta}
 \big\{\mathcal L_{\mathrm{obs}}(\psi)
 +\lambda_p\mathcal L_{\mathrm{phy}}(\psi,\theta)\big\}.$
\State Reconstruct $\bar X_t=\mathcal N_{\hat\psi}(\tau_t)$, $t=0,\ldots,T$; freeze $\hat\psi$, $\hat\theta$, and $\{\bar X_t\}$.
\State Select neighboring pairs $\mathcal A=\{(t,j):j\in\mathcal N_t\}$ with close states, available successors, and $I_j=I_t$.
\For{each $(t,j)\in\mathcal A$}
    \State Form the reconstructed and physical output secants:
    \Statex \hspace{\algorithmicindent}$\displaystyle
    \begin{aligned}
      W_{tj}&=\bar X_{j+1}-\bar X_{t+1},\\
      \Delta P_{tj}(\theta)&=P_h(\bar X_j;\theta,I_j)\\
      &\quad-P_h(\bar X_t;\theta,I_t).
    \end{aligned}$
    \State Compute discrepancy and parameter sensitivity:
    \Statex \hspace{\algorithmicindent}$\displaystyle
    \begin{aligned}
      E_{tj}&=W_{tj}-\Delta P_{tj}(\hat\theta),\\
      \mathcal S_{tj}&=\left.\partial_\theta\Delta P_{tj}(\theta)
                      \right|_{\theta=\hat\theta}.
    \end{aligned}$
\EndFor
\State Identify one shared correction using~\eqref{eq:beta_opt}:
\Statex \hspace{\algorithmicindent}$\displaystyle
\begin{aligned}
 \beta^\star=\arg\min_{\hat\theta+\beta\in\Theta}\;
 &\sum_{(t,j)\in\mathcal A}\|E_{tj}-\mathcal S_{tj}\beta\|_2^2\\
 &+\lambda_s\|D_s^{-1}\beta\|_2^2.
\end{aligned}$
\State Store $\{\bar X_t\}_{t=0}^T$, $\hat\theta$, and $\beta^\star$ for inference.
\Statex \textbf{Phase II: Counterfactual inference (no retraining)}
\State Given intervention onset $t^\prime$ and prescribed $\{I_t^{\mathrm{CF}}\}_{t=t^\prime}^{T-1}$, keep the stored quantities fixed.
\State Initialize $\delta_{t^\prime}=0$, $\widehat X_{t^\prime}^{\mathrm{CF}}=\bar X_{t^\prime}$.
\For{$t=t^\prime,\ldots,T-1$}
    \State Evaluate the nonlinear response~\eqref{eq:B}:
    \Statex \hspace{\algorithmicindent}$\displaystyle
    \begin{aligned}
      B_t(\delta_t;\theta)&=P_h(\bar X_t+\delta_t;\theta,I_t^{\mathrm{CF}})\\
      &\quad-P_h(\bar X_t;\theta,I_t).
    \end{aligned}$
    \State Differentiate the response at the current deviation:
    \Statex \hspace{\algorithmicindent}$\displaystyle
      \mathcal R_t(\delta_t)=\left.\partial_\theta B_t(\delta_t;\theta)
                            \right|_{\theta=\hat\theta}.$
    \State Propagate and anchor using~\eqref{eq:response_update} and~\eqref{eq:final_update}:
    \Statex \hspace{\algorithmicindent}$\displaystyle
    \begin{aligned}
      \delta_{t+1}&=B_t(\delta_t;\hat\theta)
                    +\mathcal R_t(\delta_t)\beta^\star,\\
      \widehat X_{t+1}^{\mathrm{CF}}&=\bar X_{t+1}+\delta_{t+1}.
    \end{aligned}$
\EndFor
\State \Return $\{\widehat X_t^{\mathrm{CF}}\}_{t=t^\prime}^{T}$.
\Statex \emph{Parameter derivatives hold states and inputs fixed and differentiate the complete solver update.}
\end{algorithmic}
\end{algorithm}

{
\section{Experimental Results}
\label{sec:experimental_results}

\subsection{Experimental Setup}
\label{subsec:experimental_setup}
\subsubsection{Aliev--Panfilov Model and Ground-Truth Parameters}
The experiments use the Aliev--Panfilov (AP) model of cardiac excitation~\cite{aliev1996model}, a two-variable reaction--diffusion model for voltage propagation and recovery. We write the voltage and recovery components of the dynamical state as $X^{\mathrm V}(\mathbf s,t)$ and $X^{\mathrm R}(\mathbf s,t)$, respectively. The model equations are
\begin{equation}
\begin{aligned}
 \partial_t X^{\mathrm V}
 &={}D\nabla_{\mathbf s}^2X^{\mathrm V}
 -kX^{\mathrm V}(X^{\mathrm V}-a)(X^{\mathrm V}-1)\\
 &\quad-X^{\mathrm V}X^{\mathrm R}+I_{\mathrm{stim}},\\
 \partial_t X^{\mathrm R}
 &={}\epsilon(X^{\mathrm V},X^{\mathrm R})
 \big[-X^{\mathrm R}-kX^{\mathrm V}(X^{\mathrm V}-a-1)\big],\\
 \epsilon(X^{\mathrm V},X^{\mathrm R})
 &={}\epsilon_0+\frac{\mu_1X^{\mathrm R}}{X^{\mathrm V}+\mu_2}.
\end{aligned}
\label{eq:ap_model}
\end{equation}
Here, 
$X^{\mathrm V}=[X_1^{\mathrm V},\ldots,X_T^{\mathrm V}]$
and $X^{\mathrm R}=[X_1^{\mathrm R},\ldots,X_T^{\mathrm R}]$
denote the spatiotemporal voltage and recovery dynamics,
respectively, where $X_t^{\mathrm V},X_t^{\mathrm R}\in\mathbb R^N$
represent the corresponding spatial maps at time step $t$,
with $N$ being the number of spatial nodes. $\mathbf s$ denotes the spatial position. In these differential equations, $t$ denotes continuous model time, whereas subscripts $t$ on sampled quantities denote discrete time indices. The scalar diffusion coefficient $D$ governs spatial voltage propagation under the assumption of homogeneous and isotropic diffusion. The parameter $k$ scales the nonlinear reaction terms, while $a$ modulates tissue excitability. The parameters $\epsilon_0$, $\mu_1$, and $\mu_2$ govern the state-dependent recovery kinetics through $\epsilon(X^{\mathrm V},X^{\mathrm R})$, influencing repolarization and action potential duration restitution. The external stimulation term $I_{\mathrm{stim}}(\mathbf s,t)$ represents the prescribed pacing input. 
For the AP model, the numerical evolution operator
under explicit Euler discretization is defined as
\begin{equation}
    P_h(X_t;\theta,I_{\mathrm{stim}})
    = X_t+hF(X_t,I_{\mathrm{stim}};\theta),
\end{equation}
where $X_t=[(X_t^{\mathrm V})^\top,
(X_t^{\mathrm R})^\top]^\top\in\mathbb R^{2N}$
is the system state, $h$ is the temporal step size,
$F$ is the vector field defined by the right-hand sides of Eq.\eqref{eq:ap_model},
and $\theta=(D,k,a,\epsilon_0,\mu_1,\mu_2)^\top$
is the physical parameter vector.

The ground-truth parameter vector for the reported experiments is
\begin{equation}
\begin{aligned}
 \theta_{\mathrm{GT}}
 &:=(D,k,a,\epsilon_0,\mu_1,\mu_2)\\
 &=(0.050,\,8.000,\,0.150,\,0.002,\,0.200,\,0.300).
\end{aligned}
\label{eq:ap_ground_truth_parameters}
\end{equation}

\subsubsection{Stimulation Protocols and Noise Conditions}

The experimental setup is illustrated in Fig.~\ref{fig:stimulation_protocols}.
A baseline stimulus is applied at the onset of the
dynamics ($t=0$) at the location indicated in the
anterior view. The resulting body-surface observations
are used to reconstruct the factual dynamics through
inverse PINN learning. Note that the ultimate objective for SGCE is to predict
counterfactual dynamics under previously unseen
stimulation protocols using only the factual
reconstruction and the available physics.

Two counterfactual scenarios are considered.
The first introduces an additional stimulus (CF-A)
at time step 100, at the location indicated in the
posterior view of Fig.~\ref{fig:stimulation_protocols}. The second introduces
two sequential stimuli, CF-A at time step 100 and
CF-B at time step 200, at their respective locations
shown in Fig.~\ref{fig:stimulation_protocols}. Both factual and counterfactual
ground-truth dynamics are generated using the AP
model, while only body-surface observations from
the factual setting are available for learning.
Three observation noise levels,
$\sigma\in\{0,0.05,0.10\}$, are considered to
evaluate the robustness of the proposed framework.
For the counterfactual dynamic experiment, the evaluation of the counterfactual prediction is conducted from time step 101 onward.

\begin{figure}[!tb]
\color{black}
\centering
\includegraphics[width=0.95\linewidth]{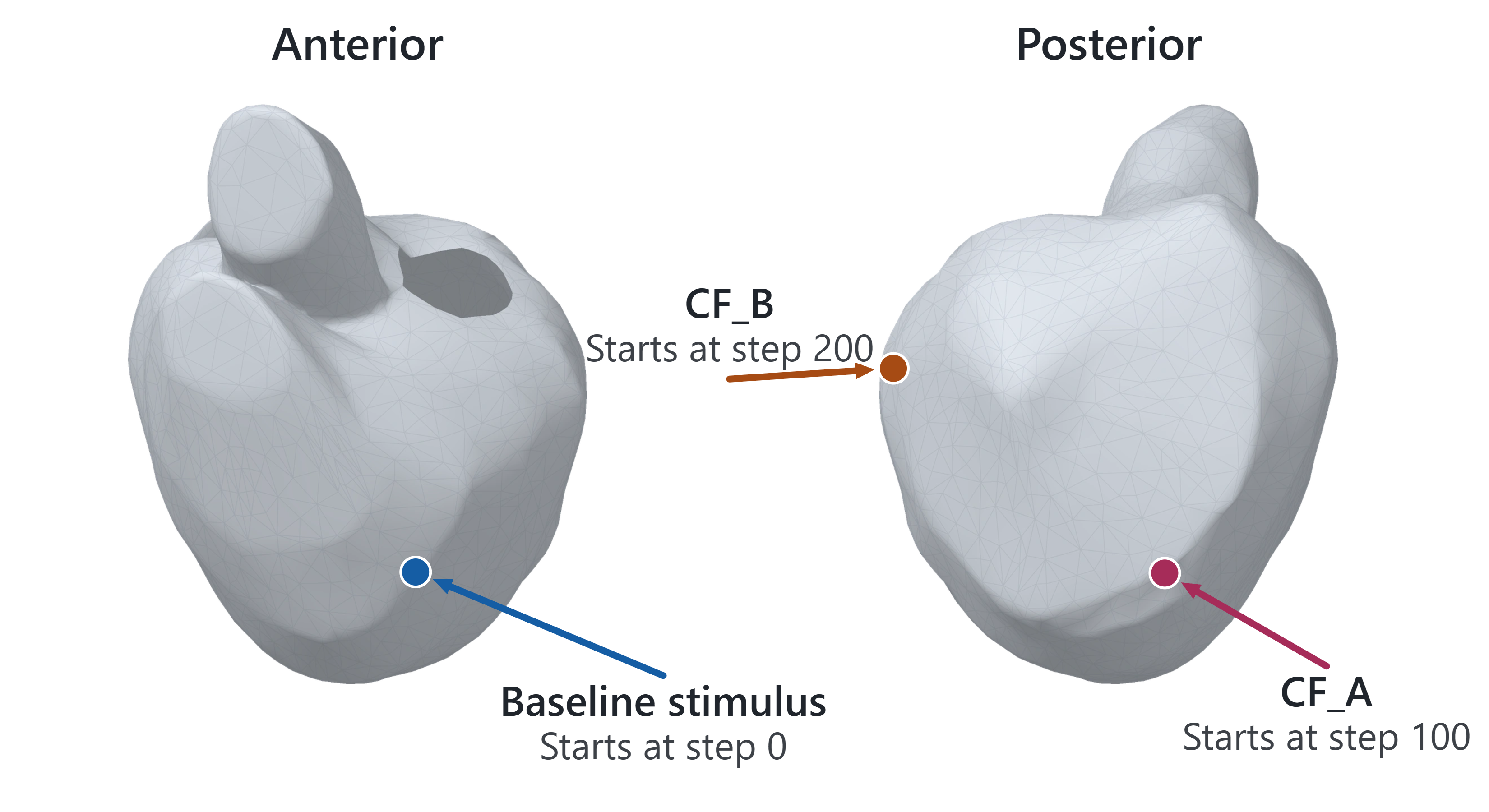}
\caption{Stimulation sites and onset times shown on anterior and posterior views of the heart. The baseline stimulus begins at time step 0 (blue), CF-A at step 100 (pink), and CF-B at step 200 (orange). The single-intervention experiment adds CF-A to the baseline protocol; the sequential-intervention experiment adds both CF-A and CF-B.}
\label{fig:stimulation_protocols}
\end{figure}

\subsubsection{Evaluation Metrics}
\noindent\textit{Voltage relative error.} Let $N$ be the number of cardiac surface nodes, $X_{ti}^{\mathrm V}$ the ground-truth normalized voltage at node $i$ and time index $t$, and $\widehat X_{ti}^{\mathrm V}$ the corresponding reconstructed or counterfactual-predicted voltage. Let $w_i\geq0$ be the normalized nodal surface-area weight, with $\sum_{i=1}^{N}w_i=1$, and let $\mathcal T_{\mathrm{RE}}$ denote the evaluation time-index set. The area-weighted relative error is defined as
\begin{equation}
\mathrm{Voltage\ RE}(\%)
=100\sqrt{\frac{
 \sum_{t\in\mathcal T_{\mathrm{RE}}}\sum_{i=1}^{N}
 w_i(\widehat X_{ti}^{\mathrm V}-X_{ti}^{\mathrm V})^2}{
 \sum_{t\in\mathcal T_{\mathrm{RE}}}\sum_{i=1}^{N}w_i(X_{ti}^{\mathrm V})^2}}.
\label{eq:voltage_re_area_weighted}
\end{equation}
The numerator and denominator each aggregate all spatial nodes and all evaluated time steps before taking the square root and ratio. For the baseline inverse PINN modeling, i.e., factual dynamic prediction, the $\mathcal T_{\mathrm{RE}}$ starts at time step 1. For the counterfactual dynamic experiment, $\mathcal T_{\mathrm{RE}}$ starts at time step 101. A smaller relative error indicates a more accurate prediction of the system dynamics.

\noindent\textit{Local activation time maps and timing error.}
A local activation time (LAT) map describes when each cardiac surface
node undergoes depolarization. Let $i\in\{1,\ldots,N\}$ index the
surface nodes, and let $X_{ti}^{\mathrm V}$ and $\widehat X_{ti}^{\mathrm V}$ denote the
ground-truth and predicted transmembrane voltages at node $i$ and
time index $t$, respectively. Within a prescribed extraction window
$\mathcal T_{\mathrm{LAT}}$, LAT is identified by the maximum voltage
upstroke. For uniformly sampled signals, the ground-truth and
predicted activation indices are
\begin{equation}
\begin{aligned}
 a_i
 &=\underset{t\in\mathcal T_{\mathrm{LAT}}}{\arg\max}
   \bigl(X_{t+1,i}^{\mathrm V}-X_{ti}^{\mathrm V}\bigr),\\
 \hat a_i
 &=\underset{t\in\mathcal T_{\mathrm{LAT}}}{\arg\max}
   \bigl(\widehat X_{t+1,i}^{\mathrm V}-\widehat X_{ti}^{\mathrm V}\bigr).
\end{aligned}
\label{eq:lat_extraction}
\end{equation}
Thus, the LAT map assigns an activation index to each evaluated
node. The same extraction rule and time window are applied to the
ground-truth and predicted signals.

The absolute activation-time error at node $i$ is
\begin{equation}
 e_i^{\mathrm{LAT}}=|\hat a_i-a_i|.
 \label{eq:lat_absolute_error}
\end{equation}
Let $\mathcal V$ denote the set of heart nodes. The LAT mean absolute
error (MAE) is calculated as the mean of the nodal errors:
\begin{equation}
 \mathrm{LAT\ MAE}
 =\frac{1}{|\mathcal V|}
  \sum_{i\in\mathcal V}|\hat a_i-a_i|.
 \label{eq:lat_mae}
\end{equation}
Here $|\mathcal V|$ is the number of evaluated nodes. Because
$a_i$ and $\hat a_i$ are discrete time indices, LAT MAE is reported
in time-step units. 

}

\subsection{Comparative Counterfactual Prediction Methods}
\label{sec:comparison_methods}

To evaluate the effectiveness of the proposed SGCE framework, we compare five counterfactual prediction methods that differ in their utilization of the reconstructed factual trajectory, identification of physical model discrepancies, and application of dynamical corrections. All methods are initialized from the same factual state reconstructed by the baseline PINN and evaluated under identical counterfactual intervention settings to ensure a fair comparison. The comparison methods are delineated as follows:

\noindent\textbf{1) Direct Physics Rollout (Direct):}
This method directly simulates the counterfactual dynamics using the
physical parameters $\hat{\theta}$ identified by the inverse PINN:
\begin{equation}
    \widehat{X}_{t+1}^{\mathrm{CF}}
    =
    P_h(\widehat{X}_t^{\mathrm{CF}};
    \hat{\theta}, I_t^{\mathrm{CF}}).
\end{equation}
After initialization, the counterfactual trajectory is propagated
solely through the physical evolution operator without further
utilizing the reconstructed factual trajectory. This method serves
as a baseline for evaluating the counterfactual prediction capability
of the identified physical model.

\noindent\textbf{2) Baseline-Anchored Propagation (Anchor):}
Instead of directly propagating the counterfactual state using direct physics rollout, Anchor
propagates the state deviation relative to the reconstructed factual
trajectory:
\begin{equation}
    \delta_{t+1} = B_t(\delta_t;\hat{\theta}),
\end{equation}
followed by the state update
$\widehat{X}_{t+1}^{\mathrm{CF}}
=\bar{X}_{t+1}+\delta_{t+1}$.
This method continuously incorporates the reconstructed factual
dynamics as a reference but does not introduce any explicit
correction to the physical response. Its comparison with Direct
isolates the contribution of factual trajectory anchoring.


\noindent\textbf{3) Unstructured Secant Correction (USC):}
USC extends Anchor by incorporating a correction operator 
identified from factual secant pairs. Specifically, USC assumes 
that the discrepancy between the factual secant response $W_{tj}$ 
extracted from the baseline PINN reconstruction and the 
corresponding physics-predicted secant response 
$\Delta P_{tj}(\hat{\theta})$ can be approximated by a linear 
mapping of the input secant:
\begin{equation}
    E_{tj}
    = W_{tj}-\Delta P_{tj}(\hat{\theta})
    \approx K_t V_{tj},
\end{equation}
where $K_t$ is a time-dependent, unstructured correction 
operator. For each reference time $t$, the secant discrepancies 
$E_{tj}$ and their corresponding input secants $V_{tj}$ are 
stacked column-wise to construct the matrices $E_t$ and $V_t$, 
respectively. The correction operator $
K_t^\star
$ is identified by jointly 
minimizing the discrepancies across all selected secant pairs:
\begin{equation}
    K_t^\star =
    \arg\min_{K_t}
    \left\|E_t-K_tV_t\right\|_F^2.
\end{equation}
The identified correction operator $
K_t^\star
$ is subsequently 
transferred to counterfactual prediction by applying it to 
the counterfactual state deviation $\delta_t$:
\begin{equation}
    \delta_{t+1}
    =
    B_t(\delta_t;\hat{\theta})
    +\alpha K_t^\star\delta_t,
\end{equation}
where $\alpha$ is a damping coefficient controlling the 
magnitude of the correction. Unlike SGCE, USC directly 
identifies and transfers a state-space correction operator 
without imposing a physical parameter structure. The comparison 
between USC and SGCE evaluates whether incorporating physical 
parameter sensitivities into secant-guided correction improves 
its generalizability to unseen counterfactual perturbations.

\noindent\textbf{4) Parameter Recalibration (Recal):}
Recal adjusts the physical parameters by minimizing the discrepancies
between the reconstructed factual states and their corresponding
one-step physics predictions. The recalibration targets the
following objective:
\begin{equation}
    \min_{\theta}
    \sum_t
    \left\|
    \bar{X}_{t+1}
    -P_h(\bar{X}_t;\theta,I_t)
    \right\|_2^2,
\end{equation}

The recalibrated parameters $\theta_{\mathrm{recal}}$ are then
used for baseline-anchored counterfactual propagation:
\begin{equation}
    \delta_{t+1}
    =
    B_t(\delta_t;\theta_{\mathrm{recal}}).
\end{equation}
Unlike SGCE, which identifies corrections by matching the evolution
of state differences, Recal focuses on matching individual factual
state transitions. This comparison evaluates the effectiveness of
secant-based correction relative to conventional parameter
recalibration.

\noindent\textbf{5) Secant-Guided Counterfactual Evolution (SGCE):}
The proposed method identifies a shared physical parameter correction
$\beta^\star$ by matching the discrepancies between reconstructed
and physics-predicted factual secants. The identified correction
is transferred to counterfactual evolution by reevaluating its
sensitivity at each counterfactual perturbation:
\begin{equation}
    \delta_{t+1}
    =
    B_t(\delta_t;\hat{\theta})
    +\mathcal{R}_t(\delta_t)\beta^\star.
\end{equation}
Rather than directly transferring a state-space correction operator or replacing the original physical parameters, SGCE transfers the identified parameter correction while retaining the factual dynamics reconstructed by the baseline PINN and the originally identified physical parameters. This formulation preserves the nonlinear physics-based response while incorporating correction information derived from the evolution of factual secants.

\subsection{Factual Dynamics Reconstruction}
\label{subsec:rv_single_stimulus}

\begin{table*}[!tb]
\centering
\caption{Voltage relative error, local activation time mean absolute error (LAT MAE, steps), and physical parameter estimates in the RV-only single-stimulus experiment.}
\label{tab:rv_single_stimulus}
\footnotesize
\setlength{\tabcolsep}{2.5pt}
\renewcommand{\arraystretch}{1.2}
\begin{tabular}{@{}lcccccccc@{}}
\hline
Condition & Voltage RE (\%) & LAT MAE (steps) & $D$ & $k$ & $a$ & $10^3\epsilon_0$ & $\mu_1$ & $\mu_2$ \\
\hline
Ground truth & --- & --- & $0.050$ & $8.000$ & $0.150$ & $2.000$ & $0.200$ & $0.300$ \\
Target range & --- & --- & $[0.025,\,0.075]$ & $[6.000,\,10.000]$ & $[0.100,\,0.200]$ & $[1.000,\,3.000]$ & $[0.100,\,0.300]$ & $[0.200,\,0.400]$ \\
\hline
$\sigma=0$ & $11.652\pm0.345$ & $5.998\pm0.355$ & $0.057\pm0.001$ & $6.019\pm0.009$ & $0.192\pm0.006$ & $2.934\pm0.007$ & $0.209\pm0.009$ & $0.360\pm0.010$ \\
$\sigma=0.05$ & $12.116\pm0.409$ & $6.103\pm0.400$ & $0.057\pm0.002$ & $6.015\pm0.007$ & $0.192\pm0.006$ & $2.936\pm0.015$ & $0.209\pm0.006$ & $0.362\pm0.009$ \\
$\sigma=0.10$ & $13.652\pm0.719$ & $6.909\pm0.495$ & $0.053\pm0.006$ & $6.007\pm0.006$ & $0.183\pm0.016$ & $2.919\pm0.052$ & $0.216\pm0.019$ & $0.363\pm0.007$ \\
\hline
\end{tabular}
\end{table*}

\begin{figure}[!tb]
\color{black}
\centering
\includegraphics[width=3in]{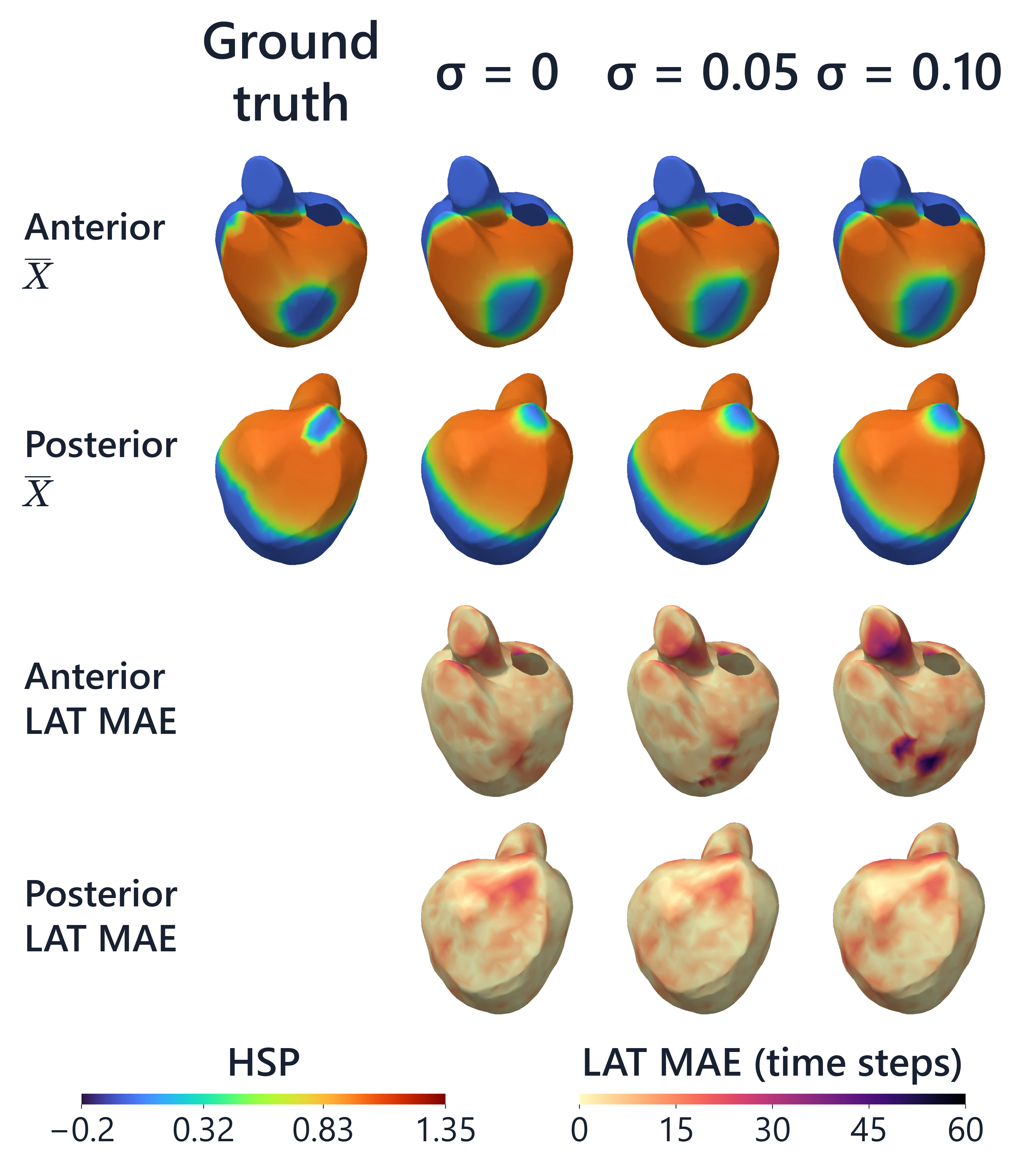}
\caption{Representative factual reconstruction in the RV-only single-stimulus experiment. The top row shows ground-truth voltage maps. Subsequent columns show PINN reconstructions for $\sigma=0$, $0.05$, and $0.10$. In each reconstruction rows, the two top maps display voltage from two views of the heart, and the two bottom maps display the corresponding signed LAT errors in time steps. 
}
\label{fig:factual_reconstruction_maps}
\end{figure}

\begin{figure}[!tb]
\color{black}
\centering
\includegraphics[width=\linewidth]{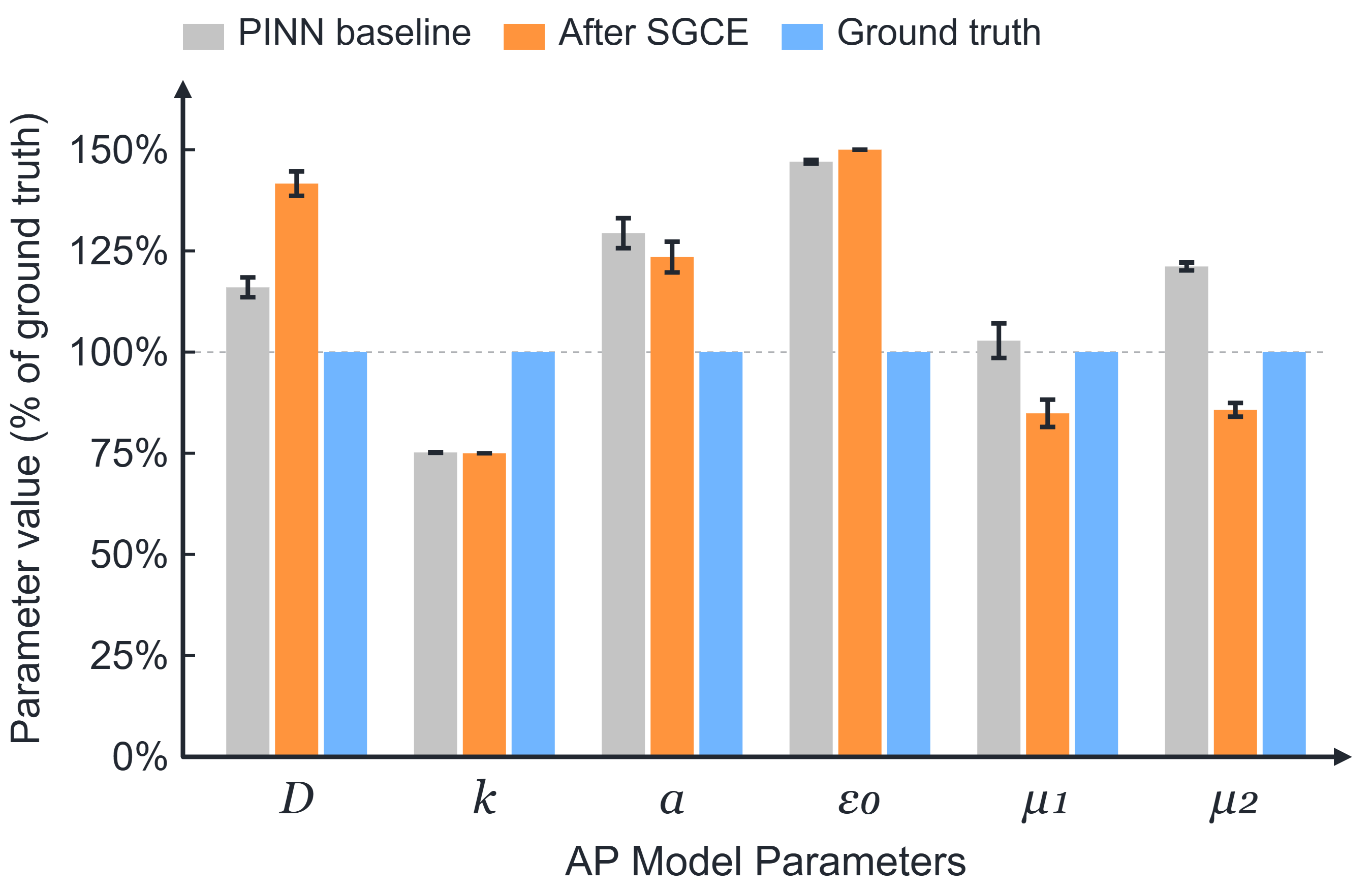}
\caption{AP parameter comparison for the PINN baseline, the condition labeled \textit{After SGCE}, and ground truth. Each parameter is expressed as a percentage of its ground-truth value, so the ground-truth reference is $100\%$ for all six parameters. The correction is identified by matching response differences; it is not required to recover the ground-truth parameters.}
\label{fig:ap_parameter_comparison}
\end{figure}

We first evaluate the inverse reconstruction of cardiac
electrical dynamics under the baseline stimulation protocol. The inverse PINN reconstructs the cardiac electrical dynamics from body-surface potential measurements while jointly estimating the physical parameters of the AP model. The reconstructed factual trajectory $\bar{X}$ and identified physical parameters $\hat{\theta}$ serve as the basis for subsequent counterfactual prediction.

Fig.~\ref{fig:factual_reconstruction_maps} illustrates the factual reconstruction accuracy under different observation noise levels. The first two rows present the anterior and posterior views of the heart-surface voltage distribution at a representative time step, providing a visual assessment of the spatial reconstruction quality. The inverse PINN successfully captures the major spatial voltage patterns observed in the ground truth at all noise levels. The remaining columns show the corresponding LAT error maps. As the noise level increases, local activation timing discrepancies become more pronounced in certain regions. However, it is worth noting that the overall spatial voltage patterns remain well preserved.

Table~\ref{tab:rv_single_stimulus} summarizes the factual reconstruction accuracy and identified physical parameters over four runs with different random seeds. As the observation
noise level increases from $0$ to $0.10$, the mean voltage RE increases from $11.652\%$ to $13.652\%$, while the mean LAT MAE increases from $5.998$ to $6.909$ time steps. Despite the degradation in reconstruction accuracy, the inverse PINN maintains relatively consistent performance across the
considered noise conditions, with voltage RE below 14\%. 

However, despite the relatively accurate reconstruction of factual dynamics, several identified physical parameters
deviate from their ground-truth values, even in the absence of observation noise. In particular, the estimated $k$ and $\epsilon_0$ approach their respective lower and upper prescribed bounds. These results demonstrate that accurate reconstruction of factual dynamics does not necessarily imply accurate identification of the underlying physical parameters. In practice, discrepancies in the identified parameters $\hat{\theta}$ are generally unavoidable
due to limited and indirect observations, the ill-posed
nature of inverse learning, and potential model inadequacy. Under such imperfect physical knowledge, how to effectively leverage the information embedded in the reconstructed factual dynamics to predict counterfactual dynamics to unseen interventions becomes a critical challenge, which motivates the subsequent investigation of the proposed SGCE framework.

\subsection{Counterfactual Prediction under a Single Intervention}

\begin{figure*}[!tb]
\color{black}
\centering
\includegraphics[width=.69\textwidth,height=.62\textheight,keepaspectratio]{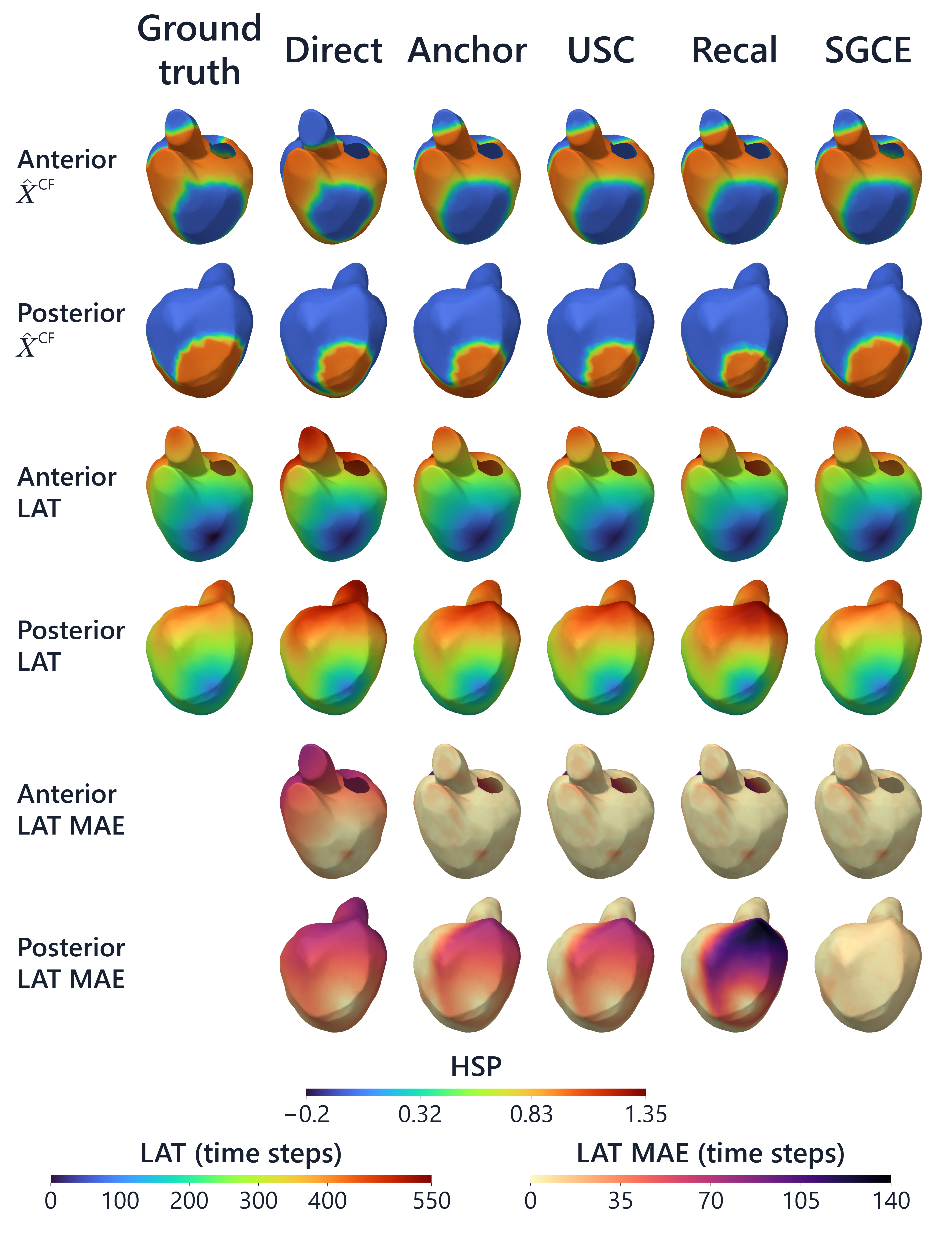}
\caption{Spatial counterfactual prediction with an LV-A intervention (CF-A) at time step 100. 
Direct, Anchor, USC, Recal, and SGCE are compared using the voltage, LAT, and LAT error maps.}
\label{fig:single_intervention_results}
\end{figure*}

\begin{table*}[!tb]
\centering
\caption{Voltage relative error (RE, \%) and local activation time mean absolute error (LAT MAE, steps) for an LV-A intervention at time step 100. The lowest error in each column is highlighted in bold.}
\label{tab:lv_a_100}
\footnotesize
\setlength{\tabcolsep}{5pt}
\renewcommand{\arraystretch}{1.2}
\begin{tabular}{@{}lcccccc@{}}
\hline
& \multicolumn{3}{c}{Voltage RE (\%)} & \multicolumn{3}{c}{LAT MAE (steps)} \\
\cline{2-4}\cline{5-7}
Method & $\sigma=0$ & $\sigma=0.05$ & $\sigma=0.10$ & $\sigma=0$ & $\sigma=0.05$ & $\sigma=0.10$ \\
\hline
Direct & $50.927\pm2.778$ & $59.195\pm17.340$ & $62.440\pm6.593$ & $49.176\pm6.850$ & $44.985\pm3.446$ & $48.251\pm9.410$ \\
Anchor & $30.624\pm1.913$ & $30.885\pm2.134$ & $35.520\pm4.089$ & $18.026\pm1.557$ & $17.888\pm0.689$ & $18.213\pm2.515$ \\
USC & $30.636\pm1.918$ & $30.896\pm2.137$ & $35.533\pm4.093$ & $18.038\pm1.564$ & $17.902\pm0.696$ & $18.230\pm2.518$ \\
Recal & $39.683\pm1.032$ & $39.858\pm1.131$ & $42.580\pm3.681$ & $25.183\pm0.862$ & $24.902\pm0.588$ & $24.740\pm2.699$ \\
\textbf{SGCE (Ours)} & $\boldsymbol{18.239\pm1.912}$ & $\boldsymbol{19.292\pm2.469}$ & $\boldsymbol{22.981\pm4.358}$ & $\boldsymbol{7.748\pm1.267}$ & $\boldsymbol{7.912\pm1.281}$ & $\boldsymbol{8.336\pm1.983}$ \\
\hline
\end{tabular}
\end{table*}

\begin{figure}[!tb]
\color{black}
\centering
\includegraphics[width=\columnwidth]{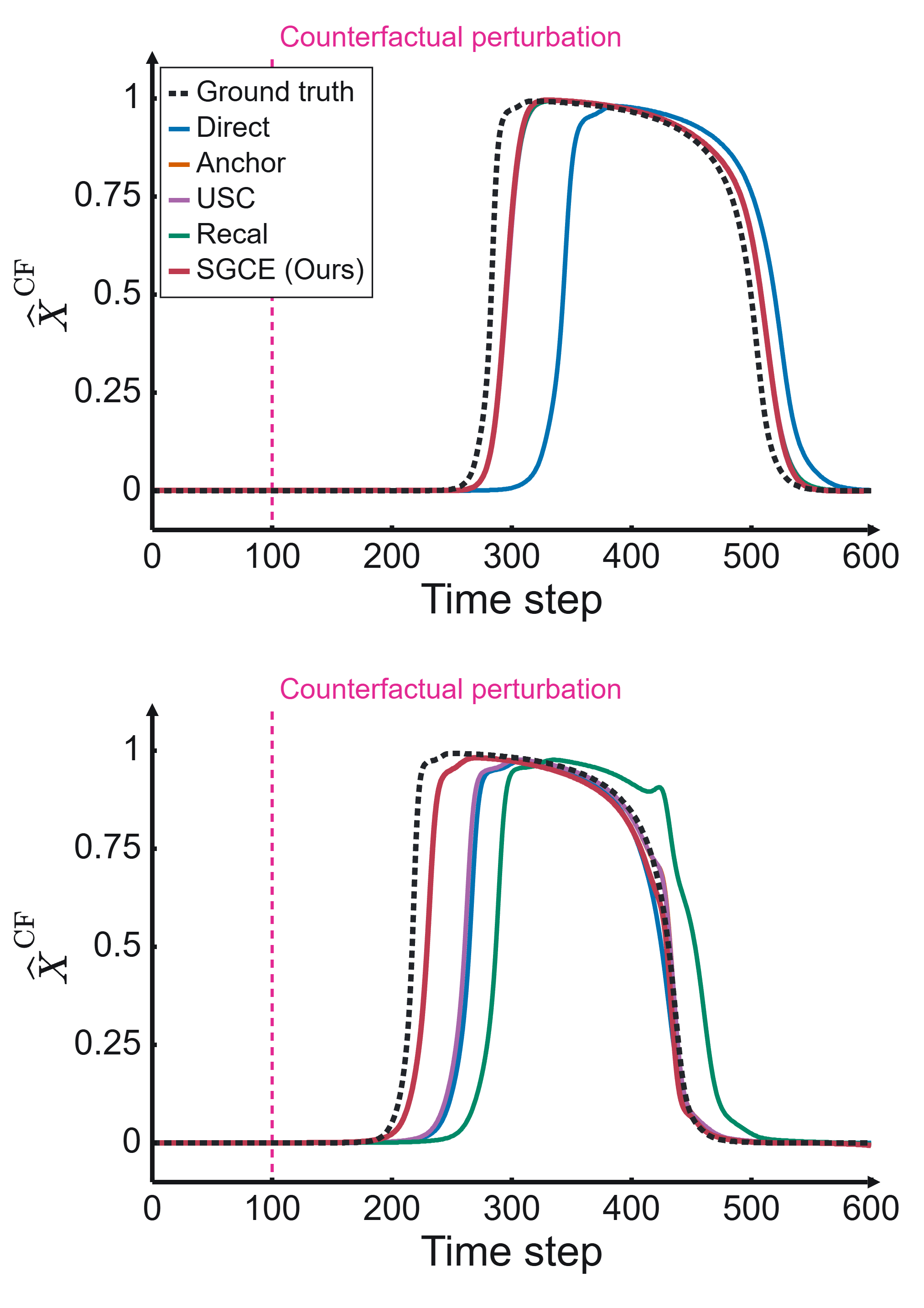}
\caption{Temporal voltage evolution with an LV-A intervention (CF-A) at time step 100. The two displayed profiles compare Direct, Anchor, USC, Recal, and SGCE with ground truth. The vertical pink dashed line marks intervention onset at step 100; black dashed curves denote ground truth, and colored curves denote the prediction methods.}
\label{fig:single_intervention_evolution}
\end{figure}

We first investigate the effectiveness of the proposed SGCE framework in predicting counterfactual dynamics under a single unseen intervention. Specifically, an additional stimulus (CF-A) is introduced at time step 100 at the location indicated in Fig.~\ref{fig:stimulation_protocols}. Given the factual dynamics reconstructed by the inverse PINN and the identified physical parameters $\hat{\theta}$, the objective is to predict the resulting counterfactual electrical dynamics without access to any observations under the modified stimulation protocol.

Fig.~\ref{fig:single_intervention_results}  compares the spatial counterfactual predictions obtained by different methods, including the predicted voltage distributions, LAT maps, and corresponding LAT errors from both anterior and posterior views. The first two rows present the predicted counterfactual voltage distributions $\widehat{X}^{\mathrm{CF}}$ at a representative time step. From the anterior view, all methods produce relatively similar spatial voltage patterns that are generally consistent with the ground truth. More pronounced differences are observed from the posterior view, where the counterfactual stimulus CF-A is introduced. Specifically, the excitation regions predicted by the competing methods are noticeably smaller than that of the ground truth, indicating that these methods underestimate the spatial propagation of electrical excitation following the intervention. In contrast, SGCE produces an excitation region whose spatial extent and morphology closely resemble those of the ground truth.

Similar observations can be made from the LAT maps presented in the middle two rows of Fig.~\ref{fig:single_intervention_results}. While the anterior LAT distributions are generally consistent with the ground truth across most methods, substantial discrepancies emerge on the posterior surface. In particular, Direct, Anchor, USC, and Recal tend to predict delayed activation over a considerable portion of the posterior surface, whereas SGCE more accurately captures the spatial activation sequence induced by the counterfactual stimulus. These differences are further highlighted by the LAT error maps in the bottom two rows. Direct exhibits substantial activation timing errors on both the anterior and posterior surfaces. Although Anchor, USC, and Recal considerably reduce the anterior LAT errors, they still exhibit pronounced errors on the posterior surface, with Recal producing the largest localized discrepancies. In comparison, SGCE achieves substantially lower LAT errors across both surfaces, particularly in regions directly affected by the counterfactual intervention. These results suggest that anchoring the prediction to the factual dynamics alone is insufficient to accurately characterize the system response to an unseen intervention. SGCE, in contrast, identifies corrections to the response sensitivity of the physical evolution operator using the reconstructed factual trajectory. By incorporating these corrections into the nonlinear evolution of intervention-induced deviations, SGCE more accurately characterizes the system's response to unseen interventions, leading to improved counterfactual dynamics prediction. 

Fig.~\ref{fig:single_intervention_evolution} further compares the predicted temporal voltage evolution at two representative spatial locations. The Direct, Anchor, USC, and Recal methods exhibit varying degrees of temporal shifts in electrical activation and recovery. In particular, the predicted voltage upstrokes are noticeably delayed relative to the ground truth. The proposed SGCE framework substantially alleviates these discrepancies, producing voltage trajectories that more closely follow the ground truth in both activation timing and overall waveform morphology, despite relying solely on body-surface measurements acquired under the factual stimulation protocol. These results demonstrate the effectiveness of the secant-guided correction in capturing the temporal response of the system to an unseen intervention.

Table~\ref{tab:lv_a_100} quantitatively compares the counterfactual prediction accuracy across different methods and observation noise levels. SGCE consistently achieves the lowest voltage RE and LAT MAE under all considered noise conditions. In the absence of observation noise, SGCE reduces the voltage RE from $30.624\%$ to $18.239\%$ and the LAT MAE from $18.026$ to $7.748$ time steps compared with Anchor, corresponding to relative error reductions of $40.4\%$ and $57.0\%$, respectively. Similar improvements are maintained as the observation noise increases. Notably, USC yields nearly identical prediction errors to Anchor, suggesting that the unstructured secant correction has limited capability to capture the dynamical response along previously unobserved state directions. The inferior performance of Recal further suggests that conventional parameter recalibration alone is insufficient for accurate counterfactual prediction. These results support the effectiveness of identifying physics-structured response corrections from reconstructed factual dynamics and transferring them to the prediction of counterfactual dynamics under unseen interventions.

Fig.~\ref{fig:ap_parameter_comparison} compares the physical parameters identified by the inverse PINN, their effective values after incorporating the SGCE correction $\hat{\theta}+\beta^\star$, and their ground-truth values. Interestingly, the identified correction does not consistently move the physical parameters toward their ground-truth values. While the corrected values of $a$ and $\mu_2$ become closer to the ground truth, those of $D$, $\epsilon_0$, and $\mu_1$ exhibit increased discrepancies, and $k$ remains largely unchanged. Nevertheless, as demonstrated by the preceding experimental results, SGCE substantially improves counterfactual prediction accuracy. This observation suggests that accurate counterfactual prediction does not necessarily require the recovery of ground-truth physical parameters. Rather than minimizing discrepancies in the physical parameter space, SGCE identifies corrections to the response sensitivity of the physical evolution operator. Such corrections may compensate for errors in both the identified physical parameters and the reconstructed factual dynamics, thereby yielding a more accurate characterization of the intervention-induced dynamical response, even when the effective physical parameters remain substantially different from their ground-truth values.

\subsection{Counterfactual Prediction under Multiple Sequential Interventions}
\label{subsec:multiple_sequential_stimuli}

\begin{figure*}[!tb]
\color{black}
\centering
\includegraphics[width=.69\textwidth,height=.62\textheight,keepaspectratio]{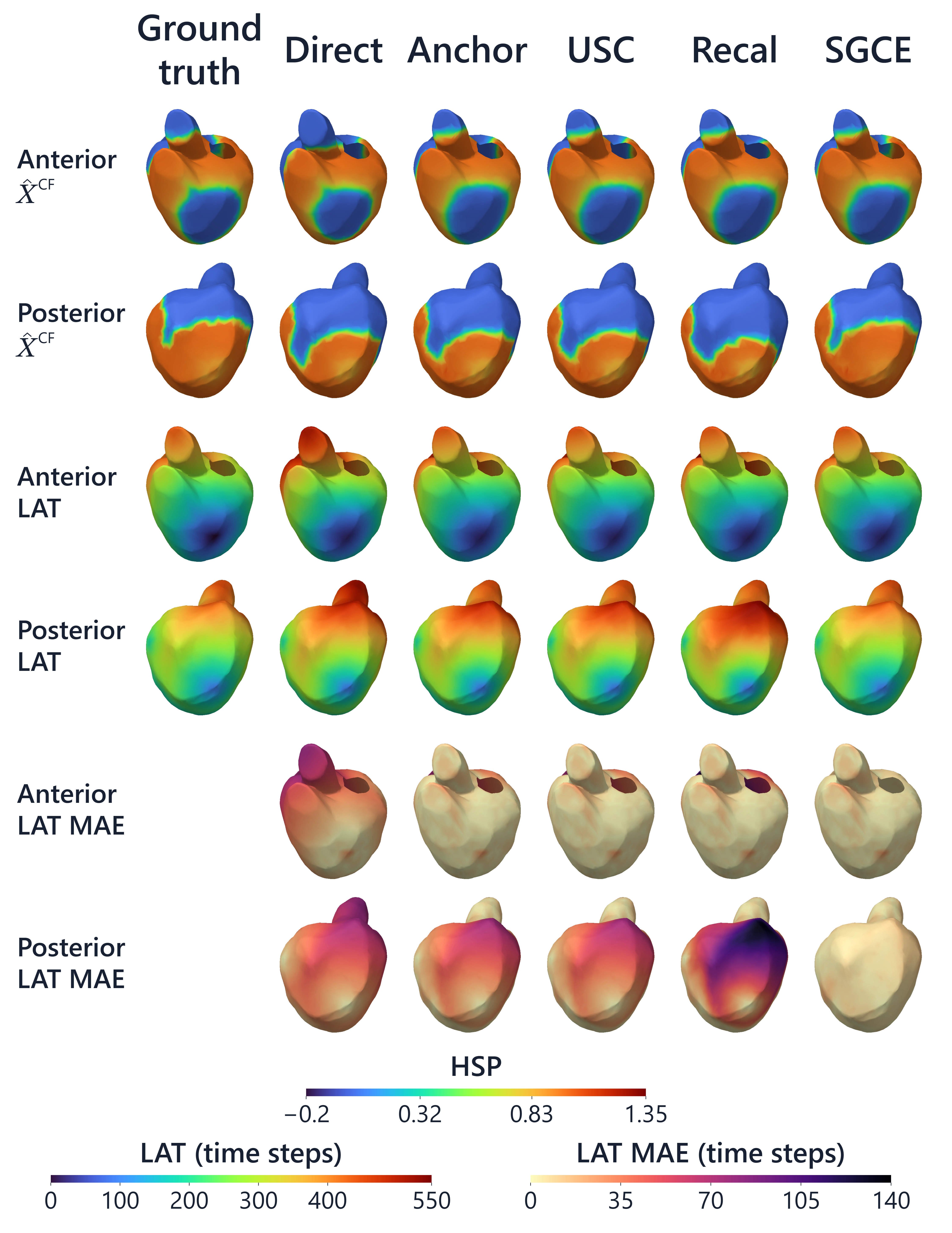}
\caption{Spatial counterfactual prediction under sequential stimulation at time steps 100 (CF-A) and 200 (CF-B). 
Direct, Anchor, USC, Recal, and SGCE are compared using the voltage, LAT, and LAT error maps.}
\label{fig:sequential_intervention_results}
\end{figure*}

\begin{table*}[!tb]

\centering
\caption{Voltage relative error (RE, \%) and local activation time mean absolute error (LAT MAE, steps) under counterfactual stimulation at time step 100 and 200, i.e., CF-A and CF-B. Voltage RE is evaluated from time step 101 onward. The lowest error in each column is highlighted in bold.}
\label{tab:multiple_sequential_stimuli}
\footnotesize
\setlength{\tabcolsep}{5pt}
\renewcommand{\arraystretch}{1.2}
\begin{tabular}{@{}lcccccc@{}}
\hline
& \multicolumn{3}{c}{Voltage RE (\%)} & \multicolumn{3}{c}{LAT MAE (steps)} \\
\cline{2-4}\cline{5-7}
Method & $\sigma=0$ & $\sigma=0.05$ & $\sigma=0.10$ & $\sigma=0$ & $\sigma=0.05$ & $\sigma=0.10$ \\
\hline
Direct & $48.075\pm2.583$ & $56.892\pm17.780$ & $59.973\pm6.869$ & $44.950\pm6.130$ & $41.244\pm3.246$ & $43.937\pm8.548$ \\
Anchor & $31.754\pm2.290$ & $31.691\pm2.396$ & $36.330\pm4.235$ & $19.151\pm1.794$ & $18.948\pm0.896$ & $19.170\pm2.912$ \\
USC & $31.756\pm2.288$ & $31.696\pm2.397$ & $36.340\pm4.240$ & $19.155\pm1.794$ & $18.957\pm0.902$ & $19.182\pm2.915$ \\
Recal & $41.802\pm1.222$ & $41.748\pm1.192$ & $44.282\pm3.862$ & $27.735\pm0.949$ & $27.391\pm0.577$ & $27.047\pm3.193$ \\
\textbf{SGCE (Ours)} & $\boldsymbol{18.861\pm2.236}$ & $\boldsymbol{19.640\pm2.522}$ & $\boldsymbol{23.428\pm4.586}$ & $\boldsymbol{7.706\pm1.337}$ & $\boldsymbol{7.850\pm1.323}$ & $\boldsymbol{8.452\pm2.002}$ \\
\hline
\end{tabular}
\end{table*}

\begin{figure*}[!tb]
\color{black}
\centering
\includegraphics[width=.77\textwidth,height=.34\textheight,keepaspectratio]{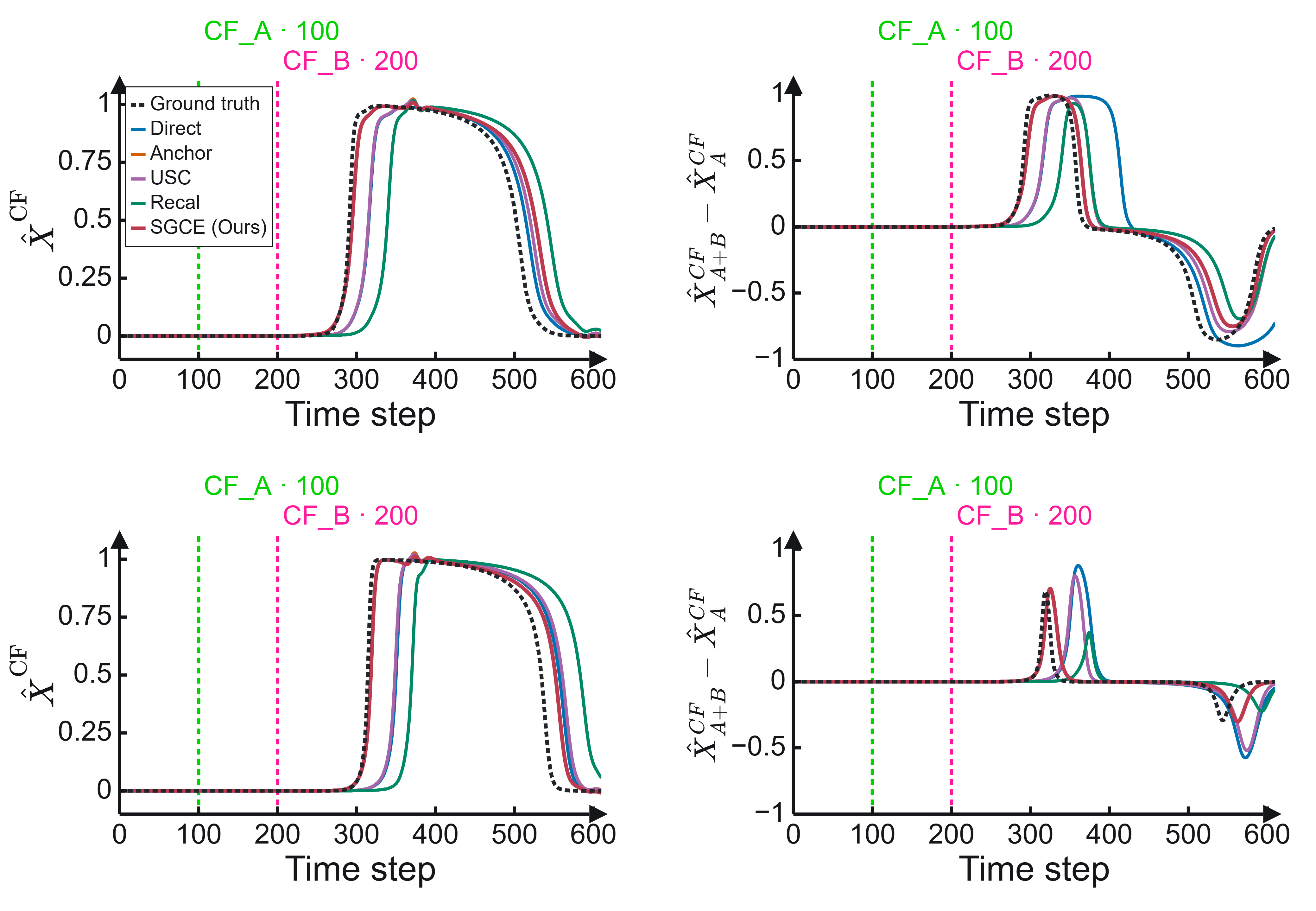}
\caption{Temporal voltage evolution under sequential stimulation at time steps 100 (CF-A) and 200 (CF-B). In each row, the left panel shows voltage trajectories with both stimuli; the right panel shows the incremental response to CF-B, computed as the two-stimulus trajectory minus the CF-A-only trajectory. Green and pink vertical dashed lines mark CF-A and CF-B, respectively. Black dashed curves denote ground truth, and colored curves denote Direct, Anchor, USC, Recal, and SGCE.}
\label{fig:sequential_intervention_evolution}
\end{figure*}

We further investigate the capability of the proposed SGCE framework to predict counterfactual dynamics under multiple sequential interventions. Unlike the single-intervention experiment, this setting requires the prediction of the system response to an additional stimulus after the system has already deviated from its factual trajectory due to a preceding intervention. Specifically, CF-A is introduced at time step 100, followed by CF-B at time step 200, at their respective locations shown in Fig.~\ref{fig:stimulation_protocols}. This sequential stimulation protocol presents a more challenging prediction task, as the response to CF-B depends not only on the underlying physical dynamics but also on the evolving counterfactual state resulting from CF-A. The objective is to accurately predict the combined effects of these interventions using the same factual reconstruction, identified physical parameters $\hat{\theta}$, and correction $\beta^\star$ obtained exclusively from the factual setting.

Fig.~\ref{fig:sequential_intervention_results} compares the spatial counterfactual predictions obtained by different methods under the sequential stimulation protocol. The first two rows present the predicted voltage distributions $\widehat{X}^{\mathrm{CF}}$ from the anterior and posterior views at a representative time step. Although the competing methods generally capture similar voltage patterns on the anterior surface, more pronounced discrepancies are observed on the posterior surface, where the additional stimuli alter the spatial propagation of electrical excitation. In particular, Direct, Anchor, USC, and Recal underestimate the spatial extent of the excitation region to varying degrees, with Recal exhibiting the most noticeable discrepancy. In contrast, the excitation region predicted by SGCE closely resembles the ground truth in both spatial extent and wavefront morphology, particularly in the region where the excitation wavefronts induced by CF-A and CF-B converge, demonstrating its capability to capture the nonlinear interactions between sequential interventions.

The LAT maps in the middle two rows of Fig.~\ref{fig:sequential_intervention_results} further illustrate the differences in the predicted spatial activation sequences between different methods. While the anterior LAT distributions remain relatively consistent with the ground truth for most methods, substantial discrepancies are observed on the posterior surface. These discrepancies are more clearly reflected in the LAT error maps presented in the bottom two rows. Direct produces considerable activation timing errors on both surfaces, while Anchor and USC effectively reduce the anterior errors but still exhibit substantial discrepancies on the posterior surface. Recal produces particularly large localized LAT errors, indicating that conventional parameter recalibration does not necessarily improve the prediction of the system response under sequential interventions. In comparison, SGCE consistently produces lower LAT errors across both surfaces. These observations suggest that identifying corrections to the response sensitivity of the physical evolution operator enables more accurate propagation of intervention-induced deviations, even when multiple interventions sequentially alter the system dynamics.

Fig.~8 further examines the temporal counterfactual prediction accuracy at two representative spatial locations. The left column presents the predicted voltage evolution under the combined CF-A and CF-B stimulation protocol. The competing methods exhibit noticeable temporal shifts in both electrical activation and recovery, with Recal particularly underestimating the speed of excitation propagation. In contrast, SGCE produces voltage trajectories that more closely follow the ground truth, particularly during the rapid activation phase. This improvement is noteworthy because the second intervention acts on an already perturbed system state, rather than directly on the reconstructed factual trajectory.

To further investigate whether the proposed framework accurately captures the incremental effect of the second intervention, the right column of Fig.~8 presents the difference between the counterfactual trajectories obtained under the combined CF-A and CF-B stimulation protocol and those obtained under CF-A alone, denoted by $\widehat{X}_{A+B}^{\mathrm{CF}}-\widehat{X}_{A}^{\mathrm{CF}}$. Unlike the complete counterfactual trajectories, this differential representation specifically highlights the additional dynamical response induced by CF-B in the presence of CF-A, providing a more direct assessment of the predicted intervention effect. As shown in the figure, the competing methods exhibit discrepancies in the onset, magnitude, and duration of the incremental response. At the first representative location, Direct substantially overestimates the duration of the positive response, while Anchor, USC, and Recal exhibit varying degrees of temporal delay. At the second location, the competing methods introduce noticeable discrepancies in both the timing and amplitude of the positive and negative response peaks. In contrast, SGCE more accurately captures the onset and magnitude of the incremental response at both locations, although some discrepancies remain during recovery. These results demonstrate that SGCE not only improves the prediction of the overall counterfactual dynamics but also more accurately characterizes the incremental dynamical effects of successive interventions. Importantly, this is achieved by retaining the correction $\beta^\star$ identified from the factual trajectory while evaluating its effect on the physical evolution operator at the evolving counterfactual state.

Table~III quantitatively compares the counterfactual prediction accuracy under sequential interventions across different methods and observation noise levels. Consistent with the single-intervention experiment, SGCE achieves the lowest voltage RE and LAT MAE across all considered noise conditions. In the absence of observation noise, SGCE reduces the voltage RE from $31.754\%$ to $18.861\%$ and the LAT MAE from $19.151$ to $7.706$ time steps compared with Anchor, corresponding to relative error reductions of $40.6\%$ and $59.8\%$, respectively. Even at the highest observation noise level ($\sigma=0.10$), SGCE maintains substantial improvements over Anchor, reducing the voltage RE and LAT MAE by $35.5\%$ and $55.9\%$, respectively. 

Notably, despite the increased complexity of the sequential stimulation protocol, the prediction errors of SGCE remain comparable to those observed in the single-intervention experiment. In contrast, USC continues to provide negligible improvement over Anchor, highlighting the limitations of directly transferring unstructured secant corrections to previously unobserved dynamical responses. Taken together, these results demonstrate the capability of SGCE to transfer response sensitivity information extracted from factual dynamics to the prediction of multiple sequential interventions, without requiring intervention-specific observations, physical parameter re-estimation, or additional network training.

\section{Conclusions}
This work presents Secant-Guided Counterfactual Evolution (SGCE), a physics-informed learning framework for predicting dynamical responses to unseen interventions from a single reconstructed factual trajectory. By exploiting the evolution of state differences embedded in factual dynamics, SGCE identifies a shared, low-dimensional correction through nonlinear secants and physical parameter sensitivities. The identified correction is transferred to counterfactual prediction through a factual-anchored propagation mechanism that preserves the nonlinear physical response without requiring additional observations or neural network retraining.
Numerical experiments on cardiac electrophysiological dynamics demonstrate that SGCE consistently improves counterfactual prediction under both individual and sequential interventions across different observation noise levels. The results further demonstrate that accurate recovery of physical parameters is not necessarily required for reliable counterfactual prediction, highlighting the importance of identifying dynamical response corrections beyond conventional state-oriented model calibration.
The proposed framework has the potential to extend beyond cardiac electrophysiology to a broad range of physical inverse problems, including thermal transport, fluid dynamics, and material deformation, where predicting system responses to unseen interventions from limited observations is of fundamental importance.

\FloatBarrier
\appendices

\section{Exact Relation to the Structured Jacobian Correction}
\label{app:jacobian_bridge}
This appendix explains a local interpretation of~\eqref{eq:response_update}; the implemented update follows directly from the parameter expansion Eq.~\eqref{eq:nonlinear_update} and does not require evaluating a state-path integral. Throughout, $\beta\in\mathbb R^m$ is a fixed parameter direction and states and inputs are held fixed during parameter differentiation.

\noindent\textit{Notation.} The state dimension is $n$, the number of physical parameters is $m$, and $h$ is the fixed integration interval. Indices $t,j,s,k$ refer to discrete times, while $\ell$ indexes parameter components. The reconstructed factual state is $\bar X_t$, the fitted physical parameter vector is $\hat\theta$, and $\Theta$ is the admissible parameter set. Inputs $I_t$ and $I_t^{\mathrm{CF}}$ are the factual and prescribed counterfactual profiles. The deviation argument $\delta\in\mathbb R^n$ is held fixed in each one-step sensitivity evaluation. The coefficient vector $\beta^\star$ is estimated by Eq.~\eqref{eq:beta_opt} and then frozen. The deviation operator \(B_t\) takes values in \(\mathbb{R}^n\), while the sensitivity matrices \(\mathcal{S}_{tj},\mathcal{R}_{t}\in\mathbb{R}^{n\times m}\) are defined in Eq.~\eqref{eq:S} and Eq.~\eqref{eq:response_sensitivity}, respectively. The norm $\|\cdot\|_2$ is Euclidean for vectors and the induced spectral norm for matrices.

For an arbitrary state $X$ and input profile $I$, define
\begin{equation}
\begin{aligned}
 K(X;\beta,I)
 &=\left.\sum_{\ell=1}^{m}\beta_\ell
 \partial_{\theta_\ell}\partial_XP_h(X;\theta,I)
 \right|_{\theta=\hat\theta},\\
 K_t(\beta)&=K(\bar X_t;\beta,I_t).
\end{aligned}
\label{eq:app_K}
\end{equation}
Here $K(X;\beta,I)$ and $K_t(\beta)$ are $n\times n$ matrices: the former is evaluated at an arbitrary state and input, and the latter at the factual baseline. They represent the first-order parameter-induced change in the physical state Jacobian. It is not generally equal to the unrestricted least-change completion $K_t^{\mathrm g}$ in~\eqref{eq:global_K}.

\subsection{Integral Identity and Proof}
Suppose $I_t^{\mathrm{CF}}=I_t$ and $P_h$ is twice continuously differentiable jointly in state and parameters on a neighborhood of the segment $\{\bar X_t+\xi\delta:0\leq\xi\leq1\}$ at $\hat\theta$. Define the vector-valued function
\begin{equation}
 q_\beta(X;I)=\left.\partial_\theta P_h(X;\theta,I)
 \right|_{\hat\theta}\beta.
 \label{eq:app_q}
\end{equation}
The vector $q_\beta(X;I)\in\mathbb R^n$ is the first-order change in the solver output along parameter direction $\beta$, evaluated at state $X$ and input $I$. The scalar $\xi\in[0,1]$ below parameterizes the straight state-space segment; it is not physical time. By~\eqref{eq:response_sensitivity}, identical inputs give
\begin{equation}
 \mathcal R_t(\delta)\beta
 =q_\beta(\bar X_t+\delta;I_t)-q_\beta(\bar X_t;I_t).
 \label{eq:app_endpoint_difference}
\end{equation}
The chain rule and equality of the continuous mixed derivatives yield
\begin{equation}
\begin{aligned}
 \frac{d}{d\xi}q_\beta(\bar X_t+\xi\delta;I_t)
 &=\partial_Xq_\beta(\bar X_t+\xi\delta;I_t)\delta\\
 &=K(\bar X_t+\xi\delta;\beta,I_t)\delta.
\end{aligned}
\label{eq:app_path_derivative}
\end{equation}
Integrating from zero to one proves the exact identity
\begin{equation}
 \boxed{\mathcal R_t(\delta)\beta
 =\int_0^1K(\bar X_t+\xi\delta;\beta,I_t)\delta\,d\xi.}
 \label{eq:app_exact_bridge}
\end{equation}
Thus, the identity is an application of the fundamental theorem of calculus and contains no state-space Taylor approximation.

If the mixed derivatives in~\eqref{eq:app_K} are additionally locally Lipschitz in $X$, a constant $L_K$ can be chosen so that $\|K(X;\beta,I_t)-K(Y;\beta,I_t)\|_2\leq L_K\|\beta\|_2\|X-Y\|_2$ on the segment. The nonnegative scalar $L_K$ bounds the variation of the mixed derivatives with state and is independent of $\beta$ on the stated domain; it is a smoothness bound, not an identified model coefficient. Subtracting $K_t(\beta)\delta$ from~\eqref{eq:app_exact_bridge} then gives
\begin{equation}
\begin{aligned}
 \|\mathcal R_t(\delta)\beta-K_t(\beta)\delta\|_2
 &\leq\int_0^1 L_K\|\beta\|_2\xi\|\delta\|_2^2\,d\xi\\
 &=\tfrac12L_K\|\beta\|_2\|\delta\|_2^2.
\end{aligned}
\label{eq:app_local_bound}
\end{equation}
This proves the local relationship stated in the main text. In particular, under identical inputs, the state Jacobian at $\delta=0$ of the implemented map $B_t(\delta;\hat\theta)+\mathcal R_t(\delta)\beta^\star$ is $J_{P,t}+K_t(\beta^\star)$. The finite-displacement implementation still evaluates~\eqref{eq:response_update}.

\subsection{Factual Secants and Induced Perturbation}
The same argument applies to the identification sensitivity: for a selected factual pair with $I_j=I_t$,~\eqref{eq:S} implies
\begin{equation}
 \mathcal S_{tj}\beta
 =\int_0^1K(\bar X_t+\xi V_{tj};\beta,I_t)V_{tj}\,d\xi.
 \label{eq:app_secant_bridge}
\end{equation}

To make the local secant approximation explicit, define the baseline mixed derivatives
\begin{equation}
\begin{aligned}
 A_{\ell,t}&:=\left.\partial_{\theta_\ell}\partial_X
 P_h(\bar X_t;\theta,I_t)\right|_{\theta=\hat\theta},\\
 K_t(\beta)&=\sum_{\ell=1}^{m}\beta_\ell A_{\ell,t}.
\end{aligned}
\label{eq:app_secant_local_basis}
\end{equation}
Each $A_{\ell,t}\in\mathbb R^{n\times n}$ describes how the baseline physical state Jacobian changes with parameter $\theta_\ell$, and $V_{tj}=\bar X_j-\bar X_t$ is the factual state displacement. Subtracting the baseline action from~\eqref{eq:app_secant_bridge} gives the exact remainder expression
\begin{equation}
\begin{aligned}
 \mathcal S_{tj}\beta-K_t(\beta)V_{tj}
 ={}&\int_0^1\big[K(\bar X_t+\xi V_{tj};\beta,I_t)\\
 &\qquad-K_t(\beta)\big]V_{tj}\,d\xi.
\end{aligned}
\label{eq:app_secant_remainder}
\end{equation}
Under the same local Lipschitz condition on the mixed derivatives used in~\eqref{eq:app_local_bound}, the remainder satisfies
\begin{equation}
\begin{aligned}
 \|\mathcal S_{tj}\beta-K_t(\beta)V_{tj}\|_2
 &\leq\int_0^1L_K\|\beta\|_2\xi\|V_{tj}\|_2^2\,d\xi\\
 &=\tfrac12L_K\|\beta\|_2\|V_{tj}\|_2^2.
\end{aligned}
\label{eq:app_secant_remainder_bound}
\end{equation}
Substituting~\eqref{eq:app_secant_local_basis} therefore yields
\begin{equation}
\boxed{\begin{aligned}
 \mathcal S_{tj}\beta
 ={}&\sum_{\ell=1}^{m}\beta_\ell A_{\ell,t}V_{tj}\\
 &+O\!\left(\|\beta\|_2\|V_{tj}\|_2^2\right).
\end{aligned}}
\label{eq:app_secant_local_approximation}
\end{equation}
This is a local approximation in the state displacement $V_{tj}$; the action is linear in $\beta$, and no further parameter-space Taylor truncation is introduced in passing from the integral identity to this formula.

Identification and inference therefore evaluate the same parameter-sensitivity principle at different pairs of states and inputs; their sensitivity matrices need not be equal.

For an actively changed input, define
\begin{equation}
 U_t(\theta)=P_h(\bar X_t;\theta,I_t^{\mathrm{CF}})
             -P_h(\bar X_t;\theta,I_t).
 \label{eq:app_input_response}
\end{equation}
The vector $U_t(\theta)\in\mathbb R^n$ isolates the solver output change caused by changing the input at the same baseline state and parameters. Splitting $B_t$ into a state difference at $I_t^{\mathrm{CF}}$ and $U_t$, and applying the preceding proof, gives
\begin{equation}
\begin{aligned}
 \mathcal R_t(\delta)\beta
 ={}&\int_0^1K(\bar X_t+\xi\delta;\beta,I_t^{\mathrm{CF}})
              \delta\,d\xi\\
 &+\left.\partial_\theta U_t(\theta)\right|_{\hat\theta}\beta.
\end{aligned}
\label{eq:app_active_input_bridge}
\end{equation}
The last term can be nonzero at $\delta=0$. Hence the identical-input formula alone does not describe an active intervention. Both contributions are already included when~\eqref{eq:response_sensitivity} is evaluated directly; no additional correction or numerical path integration is introduced.

\section{A Common Effective Parameter Correction}
\label{app:shared_correction}
The reuse of $\beta^\star$ in~\eqref{eq:response_update} requires a modeling assumption beyond the parameter Taylor identity. Let $\beta^\circ$ be one fixed admissible correction, $\hat\theta+\beta^\circ\in\Theta$, and write
\begin{equation}
 \mathcal G_h(X,I)=P_h(X;\hat\theta+\beta^\circ,I)
                    +r^\circ(X,I).
 \label{eq:app_shared_model}
\end{equation}
Here $\mathcal G_h$ denotes the true transition map and $P_h$ the available physical solver. The fixed vector $\beta^\circ\in\mathbb R^m$ is a hypothetical common effective correction used for analysis; it is unknown and is not an additional fitted quantity. It differs from the data-derived estimate $\beta^\star$. The state-space vector $r^\circ(X,I)\in\mathbb R^n$ is the true map minus the solver evaluated at $\hat\theta+\beta^\circ$, so it represents the remaining model discrepancy at that state and input. Equation~\eqref{eq:app_shared_model} defines a residual for any correction; the substantive assumption is that one correction shared across time and the prescribed interventions leaves sufficiently small \emph{response differences} in the residual throughout the intended domain. It does not require $r^\circ$ itself to vanish or the effective parameters to equal the true physical parameters.

\subsection{Connection to Factual Identification}
For a factual reconstructed transition define
\begin{equation}
 \kappa_s=\bar X_{s+1}-\mathcal G_h(\bar X_s,I_s).
 \label{eq:app_reconstruction_defect}
\end{equation}
The vector $\kappa_s\in\mathbb R^n$ is the one-step inconsistency of the reconstructed trajectory with the true transition map. It vanishes for exact factual transitions and is distinct from the physical-model residual $r^\circ$. Substituting~\eqref{eq:app_shared_model} into the secant discrepancy definition and expanding only the parameter dependence gives
\begin{equation}
\begin{aligned}
 E_{tj}={}&\mathcal S_{tj}\beta^\circ+\rho_{tj}^{\mathrm{sec}}\\
 &+r^\circ(\bar X_j,I_j)-r^\circ(\bar X_t,I_t)\\
 &+\kappa_j-\kappa_t,
\end{aligned}
\label{eq:app_factual_identification}
\end{equation}
The vector $\rho_{tj}^{\mathrm{sec}}\in\mathbb R^n$ is the parameter Taylor remainder of the physical output secant:
\begin{equation}
\begin{aligned}
 \rho_{tj}^{\mathrm{sec}}:={}&\Delta P_{tj}(\hat\theta+\beta^\circ)
                         -\Delta P_{tj}(\hat\theta)\\
 &-\mathcal S_{tj}\beta^\circ.
\end{aligned}
\label{eq:app_secant_parameter_remainder}
\end{equation}
Here $\Delta P_{tj}$ is the difference between the two complete solver outputs defined in Section~\ref{subsubsec:nonlinear_secant}; $E_{tj}$ is the reconstructed output secant minus its physical prediction, as defined in Section~\ref{subsec:structured}. The superscript $\mathrm{sec}$ labels a secant remainder and is not an exponent. This remainder is $O(\|\beta^\circ\|_2^2)$ under bounded second parameter derivatives, whereas $\kappa_j-\kappa_t$ and the difference in $r^\circ$ are reconstruction and model-discrepancy terms. Thus~\eqref{eq:beta_opt} seeks an estimate of the common direction from factual response differences when these remainder and residual-difference terms are small. It does not establish that the direction is uniquely identifiable or that the same residual condition holds under an unseen input.

\subsection{Effect on the Counterfactual Response}
At a fixed deviation, define the true response anchored at the reconstructed reference and its residual difference by
\begin{equation}
\begin{aligned}
 H_t(\delta)&=\mathcal G_h(\bar X_t+\delta,I_t^{\mathrm{CF}})
                  -\mathcal G_h(\bar X_t,I_t),\\
 \Delta r_t^\circ(\delta)&=r^\circ(\bar X_t+\delta,I_t^{\mathrm{CF}})
                  -r^\circ(\bar X_t,I_t).
\end{aligned}
\label{eq:app_true_response}
\end{equation}
Both $H_t(\delta)$ and $\Delta r_t^\circ(\delta)$ are state-space vectors in $\mathbb R^n$. The first is the true dynamical response between the two specified state--input pairs anchored at $\bar X_t$; the second is the difference of the unexplained model residuals at those same pairs. For the fixed correction $\beta^\circ$, define the parameter Taylor remainder explicitly as
\begin{equation}
\begin{aligned}
 \rho_t^B(\delta):={}&B_t(\delta;\hat\theta+\beta^\circ)
                  -B_t(\delta;\hat\theta)\\
 &-\mathcal R_t(\delta)\beta^\circ.
\end{aligned}
\label{eq:app_B_parameter_remainder}
\end{equation}
Thus $\rho_t^B(\delta)\in\mathbb R^n$ is exactly the response contribution omitted by the first-order parameter expansion; the superscript $B$ identifies the expanded operator, not a power. Its dependence on the fixed $\beta^\circ$ is suppressed in the notation. Using~\eqref{eq:app_shared_model} and~\eqref{eq:nonlinear_update} yields
\begin{equation}
\begin{aligned}
 H_t(\delta)={}&B_t(\delta;\hat\theta)
       +\mathcal R_t(\delta)\beta^\circ\\
       &+\rho_t^B(\delta)+\Delta r_t^\circ(\delta).
\end{aligned}
\label{eq:app_response_expansion}
\end{equation}
Define $F_t(\delta):=B_t(\delta;\hat\theta)+\mathcal R_t(\delta)\beta^\star\in\mathbb R^n$ as the implemented deviation-update map, so $\delta_{t+1}=F_t(\delta_t)$. This notation abbreviates the existing update and introduces no additional learned model. Its one-step difference from $H_t$ is exactly
\begin{equation}
\begin{aligned}
 H_t(\delta)-F_t(\delta)
 ={}&\underbrace{\mathcal R_t(\delta)(\beta^\circ-\beta^\star)}
      _{\text{correction-estimation error}}\\
 &+\underbrace{\rho_t^B(\delta)}
      _{\text{parameter Taylor remainder}}\\
 &+\underbrace{\Delta r_t^\circ(\delta)}
      _{\text{residual response difference}}.
\end{aligned}
\label{eq:app_one_step_error}
\end{equation}
Let $M_t\geq0$ bound the operator norm of the second parameter derivative of $B_t(\delta;\theta)$ along the segment from $\hat\theta$ to $\hat\theta+\beta^\circ$, with the deviation and inputs fixed. This norm is the supremum of the resulting state-vector norm over two unit parameter directions. It is a curvature bound used for analysis, not a parameter estimated by the algorithm. Then $\|\rho_t^B(\delta)\|_2\leq\tfrac12M_t\|\beta^\circ\|_2^2$. Equation~\eqref{eq:app_one_step_error} separates parameter-estimation error, parameter truncation, and unexplained response discrepancy. It explains why the same coefficients can be used with a newly evaluated $\mathcal R_t(\delta)$ under the common-correction hypothesis, while providing no automatic guarantee of transfer from factual fitting alone. It is an error analysis, not an instruction to evaluate the fully nonlinear parameter-shifted simulator during inference. Note that this decomposition characterizes the one-step response error relative to the reconstructed factual state. The overall counterfactual prediction error additionally depends on factual reconstruction inaccuracies and the accumulation of errors during recursive propagation.

\section*{Acknowledgment}
The author thanks K. Bilchick and D. Bivona for providing the heart geometry used in the numerical experiments.

\bibliographystyle{IEEEtran}
\bibliography{references}
\end{document}